\documentclass[11pt]{article}
\usepackage{copanion-report}
\usepackage{algorithm,algorithmic}
\usepackage{titletoc}
\usepackage[figuresright]{rotating}
\renewcommand{\reportauthors}{\textbf{Xiaohe Bo}\textsuperscript{1,$\dagger$,$\ddagger$}, \textbf{Ruifeng Hu}\textsuperscript{2,$\dagger$,$\ddagger$}, \textbf{Jianxun Lian}\textsuperscript{3,*}, \textbf{Haotian Li}\textsuperscript{3}, \textbf{Ji Zhu}\textsuperscript{3,$\ddagger$}, \textbf{Hao Liao}\textsuperscript{2,*}, \textbf{Xu Chen}\textsuperscript{1,*}}
\renewcommand{\reportaffiliation}{\textsuperscript{1}Renmin University of China\quad
  \textsuperscript{2}Shenzhen University\quad
  \textsuperscript{3}Microsoft Research Asia}
\renewcommand{\reportcontact}{\textcolor{CopanionMuted}{xiaohe@ruc.edu.cn, jianxun.lian@outlook.com}}
\renewcommand{\reportauthorlegend}{\textsuperscript{$\dagger$}Equal contribution,
  \textsuperscript{$\ddagger$}Work done during an internship at MSRA,
  \textsuperscript{*}Co-corresponding authors}
\renewcommand{\reportcode}{\url{https://aka.ms/research-ai-agent}}
\begin{document}
\makereporttitle
\begin{abstract}

Autonomous research is attracting growing interest, with promising progress toward accelerating scientific discovery and AI research and development.
However, current systems can stagnate in local exploration and produce hallucinated or insufficiently validated findings.
Their expanding research trajectories also make it difficult for researchers to assess progress, scrutinize evidence, and intervene effectively.
To address these challenges, we propose three core principles for \textbf{Trustworthy Auto-Research}: \textbf{Self-Improvement}, \textbf{Auditability}, and \textbf{Human Agency}.
Guided by these principles, we introduce \copanion{}, an AI research agent that combines autonomous exploration with effective, intermittent human participation.
Copanion integrates experience-driven method evolution, structured evidence contracts, and interactive Generative-UI Reports, alongside proactive and reactive human steering and budget-aware execution.
Across open-ended scientific research, ML engineering, and LLM post-training tasks, Copanion improves paper-review scores by 7.0\% over the strongest baseline, develops recommender models surpassing human-designed SOTA and Codex-developed methods, and achieves 25\% higher reasoning accuracy than Codex on post-training.
Evidence audits show greater artifact completeness with 51.7\% fewer file reads per claim than the best baseline, while case studies demonstrate how human steering corrects goal drift and renews stalled exploration.
Copanion provides a practical foundation for trustworthy autonomous research, uniting sustained scientific progress with auditable evidence and human agency.

\reportmetadata
\end{abstract}
\vspace{-2pt}

\begin{figure}[htbp]
\centering
\includegraphics[width=0.97\linewidth]{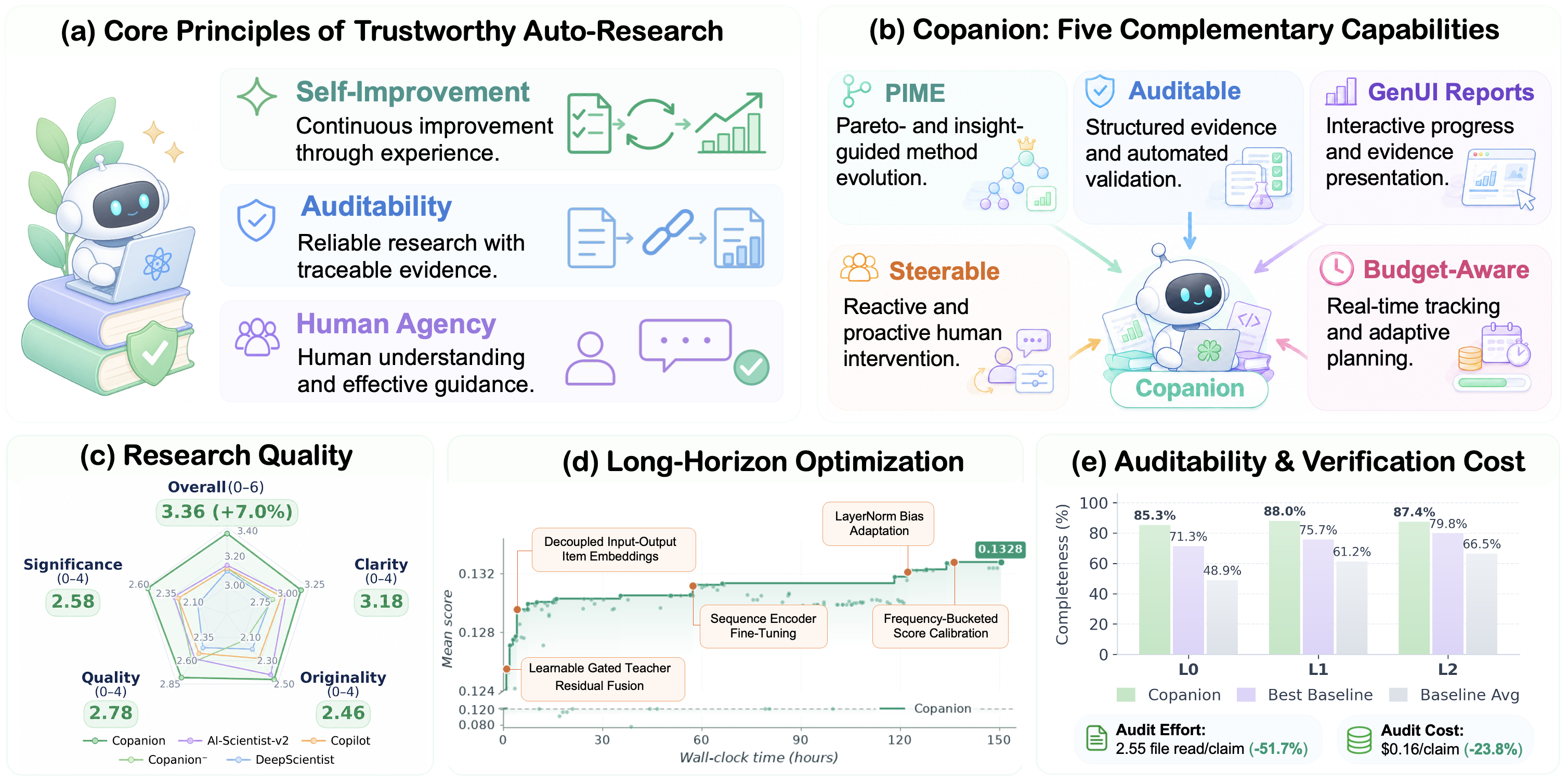}
\caption{\textbf{Copanion: proposed principles, system capabilities, and representative results.}
(a) Three proposed design principles for Trustworthy Auto-Research.
(b) Copanion's five complementary capabilities.
(c) Research quality on Scientist-Bench.
(d) Performance and method innovations in recommender systems.
(e) Evidence completeness and verification cost.}
\label{fig:human-centered-auto-research}
\end{figure}

\section{Introduction}
\label{sec:introduction}

Rapid advances in large language models (LLMs)~\citep{ref:gpt4,ref:llama3} and agentic frameworks~\citep{ref:react,ref:pi,ref:openclaw,ref:hermes_agent} are extending AI capabilities from knowledge-intensive reasoning to sustained execution of complex tasks, with growing applications in software engineering~\citep{ref:swe_agent} and algorithm discovery~\citep{ref:alpha_evolve}.
This progress has stimulated growing interest in autonomous research, where AI agents undertake scientific investigation through iterative exploration and experimentation~\citep{ref:ai_scientist,ref:ai_scientist_v2,ref:ai_researcher}.
As research assistants, these agents help researchers test hypotheses and explore alternative solutions~\citep{ref:agent_laboratory,ref:ai_co_scientist}.
With greater autonomy, they can formulate research questions, develop and implement methods, evaluate outcomes, and revise research plans in response to new evidence~\citep{ref:code_scientist,ref:ai_scientist_v2}.
By shortening the cycle between ideas and evidence and expanding the scope of exploration, autonomous research has the potential to reshape scientific workflows and accelerate discovery.

However, rapidly generated, polished research outputs can conceal serious weaknesses in the underlying work.
Recent benchmarks document claims of unperformed work and numerical results inconsistent with execution records~\citep{ref:into_unknown}, experiments whose protocols and evidence fail to establish the central scientific contribution~\citep{ref:researchclawbench}, and methodological flaws, fabricated results, and reproducibility failures~\citep{ref:mlreplicate}.
Agent-designed evaluations can themselves yield unreliable feedback~\citep{ref:evalresearchbench}, while prolonged exploration may remain confined to unproductive local directions~\citep{ref:arbor,ref:loongflow}.
Without timely inspection and correction, such failures can waste computational resources on directions misaligned with the researcher's intent or lead researchers to accept unsupported conclusions.
Yet expanding research trajectories and accumulating artifacts make progress assessment, evidence verification, and effective intervention increasingly difficult~\citep{ref:verification_gap,ref:agent_gui}.
This raises a critical question: \textbf{How can we sustain productive autonomous research while ensuring auditable evidence and effective human oversight?}

We therefore propose three principles for \textbf{Trustworthy Auto-Research}: \textbf{Self-Improvement}, \textbf{Auditability}, and \textbf{Human Agency} (Figure~\ref{fig:human-centered-auto-research}).
Under these principles, agents revise hypotheses and improve methods based on experimental feedback, while researchers can assess progress, inspect evidence, and redirect research when needed.
We view them as a starting point for {Trustworthy Auto-Research} (Figure~\ref{fig:human-centered-auto-research}a):

\begin{reportbox}{Proposed Design Principles}
\begin{itemize}

\item \textbf{Self-Improvement:} The system should autonomously explore promising research directions, learn from experimental feedback, and use accumulated experience to continuously improve research methods and outcomes.

\item \textbf{Auditability:} The system should systematically preserve complete and traceable research evidence, maintaining clear links between scientific claims and supporting artifacts to enable efficient inspection and independent reproduction of findings.

\item \textbf{Human Agency:} The system should enable researchers to readily understand research progress, exercise scientific judgment, and provide timely feedback to guide ongoing research and subsequent exploration.

\end{itemize}
\end{reportbox}

Building on these principles, we introduce \copanion{} (\underline{Co}operative AI Com\underline{panion}), an end-to-end research agent with five complementary capabilities (Figure~\ref{fig:human-centered-auto-research}b).
\textbf{PIME} supports \textbf{Self-Improvement} by combining Pareto-guided tree search with insights from prior experiments to evolve research methods.
Structured evidence contracts provide the basis for \textbf{Auditability}: they link reported findings to supporting artifacts, and automated validation checks whether the required evidence is present.
To support \textbf{Human Agency}, \textbf{Generative-UI Reports} let researchers assess progress, inspect evidence, and ask follow-up questions, while reactive and proactive steering allow them to redirect the work directly or respond to requests for guidance from the agent.
Budget-aware execution applies across the workflow, using the remaining budget to guide decisions about experimentation, validation, and final reporting.
Our evaluation covers open-ended scientific research on Scientist-Bench, machine learning engineering on MLE-bench, and extended studies of recommendation model design and LLM post-training.
We complement these tasks with independent evidence audits, reporting and steering case studies, and experiments under different time budgets.
Copanion's gains in research quality and model performance are accompanied by more complete evidence and lower audit effort (Figure~\ref{fig:human-centered-auto-research}c--e).
The steering cases illustrate a complementary role for human judgment: correcting goal drift and redirecting unproductive search.
Our main contributions are as follows:
\begin{itemize}
\item We develop {PIME}, which combines Pareto-guided tree search with insights from prior experiments to improve candidate methods and explore alternative research directions. Ablations on recommendation and LLM post-training tasks show that both components contribute to the performance gains.
\item We combine structured evidence contracts, automated validation, and {Generative-UI Reports} in a workflow that lets researchers trace reported findings to their supporting artifacts and use this evidence to guide subsequent work.
\item Copanion improves the overall Scientist-Bench paper-review score by 7.0\% over the strongest baseline and achieves an Any Medal Rate of 65.78\% on MLE-bench. In long-running studies, it outperforms Codex in recommendation model design and LLM post-training, with a 25\% relative gain in GPQA accuracy.
\item Independent audits find more complete evidence and 51.7\% fewer file reads efforts per claim than Codex. Case studies show how human feedback corrects goal drift and redirects unproductive exploration; budget experiments demonstrate better adaptation to time limits than most baselines.
\end{itemize}

\section{Related Work}
\label{sec:related-work}

\paragraph{Autonomous Scientific Research.}
Research agents address tasks such as idea generation~\citep{ref:scimon,ref:research_agent} and scientific writing~\citep{ref:auto_survey,ref:paper_orchestra}. End-to-end approaches extend this scope to problem formulation,
experimentation, analysis, and manuscript preparation~\citep{ref:ai_scientist,ref:ai_researcher,ref:omni_scientist,ref:nano_research}, combining workflow orchestration with iterative search and review~\citep{ref:ai_scientist_v2,ref:deep_scientist,ref:code_scientist,ref:autoresearchclaw,ref:scientist_two}. Improvement comes from revising hypotheses through review and reflection~\citep{ref:ai_co_scientist,ref:cycle_researcher} and searching over algorithm or pipeline implementations~\citep{ref:alpha_evolve,ref:rd_agent,ref:pievolve,ref:mlevolve}. The reuse of experimental history takes several forms: MARS retains lessons from comparisons between solutions in cost-constrained tree search~\citep{ref:mars}; LoongFlow maintains evolutionary memory within a plan-execute-summarize cycle~\citep{ref:loongflow}; and Arbor records hypotheses, evidence, and insights in a persistent tree~\citep{ref:arbor}. Copanion differs in how it combines multi-objective search with experience reuse. Its method evolution component, PIME, selects candidates by Pareto rank and diversity, recommends parents through UCT, and draws on experimental insights across branches to guide the next method design.

\paragraph{Trustworthy Auto-Research.}
Assessing research reliability requires checking reported claims against the work performed. Into the Unknown~\citep{ref:into_unknown} and ResearchClawBench~\citep{ref:researchclawbench} use task-specific scientific requirements to assess research outcomes, while MLReplicate compares automated reviews with expert assessments of methodology and reproducibility~\citep{ref:mlreplicate}. EvalResearchBench extends this concern to the evaluators that agents build to guide their own improvement~\citep{ref:evalresearchbench}. A survey of autonomous research agents documents gaps between code availability and the evidence needed to verify claims~\citep{ref:verification_gap}. Data-to-paper and Kosmos link findings to supporting evidence~\citep{ref:data_to_paper,ref:kosmos}, and ScientistOne maintains a Chain-of-Evidence throughout research, with audits of scores, references, and method-code consistency~\citep{ref:scientist_one}. Human judgment enters through interactive ideation~\citep{ref:co_quest,ref:iris,ref:ai_co_scientist} and feedback during execution~\citep{ref:agent_laboratory,ref:free_phd,ref:autoresearchclaw,ref:the_agentic_scientist}. AgentGUI makes ongoing trajectories available for inspection and manual or automated steering~\citep{ref:agent_gui}; Inflak addresses how human-agent interactions are planned and rendered~\citep{ref:inflak}. Copanion makes registered evidence the common basis for audit and intervention. Evidence contracts and structural checks maintain these records during research, and GenUI Reports make them available for inspection, follow-up questions, and steering of subsequent work.

\begin{figure}[!t]
\centering
\includegraphics[width=0.98\linewidth]{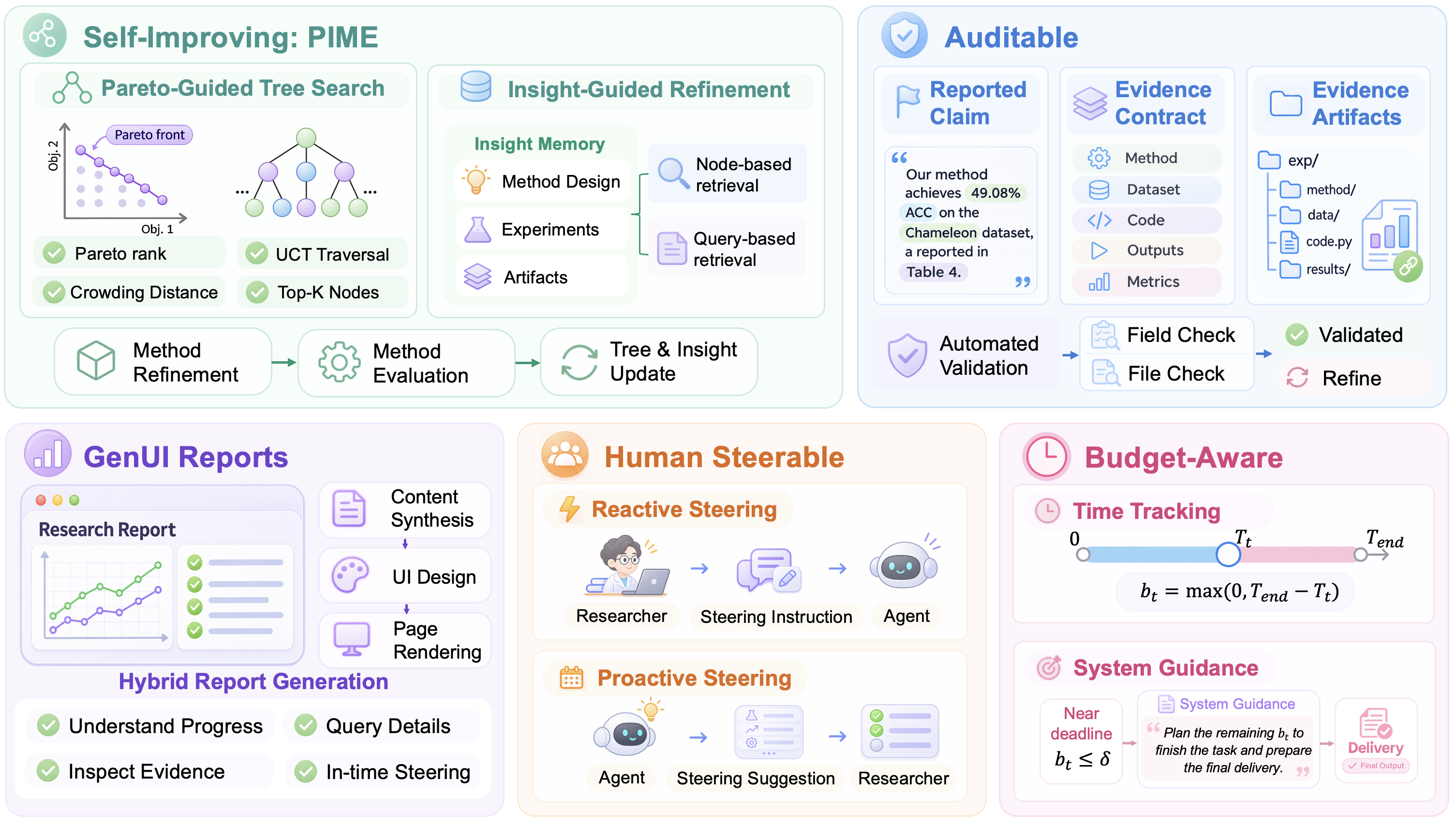}
\caption{\textbf{Five core capabilities of Copanion.}
PIME combines Pareto-guided search with insight-guided refinement.
Evidence contracts and automated validation enable evidence tracking.
Generative-UI Reports support interactive progress understanding and evidence inspection.
Proactive and reactive steering enable human intervention, while budget-aware execution adapts research to remaining time.}
\label{fig:architecture}
\end{figure}

\section{Method}
\label{sec:system}

Copanion realizes the core principles of Trustworthy Auto-Research through five complementary capabilities (Figure~\ref{fig:architecture}).
During autonomous execution, PIME combines Pareto-guided tree search with insight-guided refinement for continuous method improvement (Section~\ref{sec:self-improving-research}), while structured evidence contracts and automated validation ensure evidence completeness and traceability (Section~\ref{sec:evidence-workspace}). To facilitate human participation, Copanion proactively generates interactive Generative-UI Reports that present research progress and supporting evidence (Section~\ref{sec:research-reporting}). Researchers can further inspect findings, request follow-up analysis, and steer ongoing research through reactive and proactive mechanisms (Section~\ref{sec:human-steering}). Meanwhile, real-time budget tracking and system-level guidance enable the agent to adapt its research strategy to the available time budget (Section~\ref{sec:budget-aware-improvement}). We detail these mechanisms in the following subsections.

\begingroup
\setlength{\parskip}{4pt}
\setlength{\abovedisplayskip}{4pt plus 1pt minus 1pt}
\setlength{\belowdisplayskip}{4pt plus 1pt minus 1pt}
\setlength{\abovedisplayshortskip}{3pt plus 2pt}
\setlength{\belowdisplayshortskip}{5pt plus 2pt minus 2pt}
\titlespacing*{\paragraph}{0pt}{8pt}{0.65em}
\clubpenalty=10000
\widowpenalty=10000
\displaywidowpenalty=10000
\subsection{Pareto- and Insight-Guided Method Evolution}
\label{sec:self-improving-research}

Continuous self-improvement requires agents to explore promising research directions and leverage accumulated experience to guide method development. To this end, we introduce \textbf{PIME}, a Pareto- and Insight-Guided Method Evolution framework that integrates two complementary mechanisms: \textbf{Pareto-Guided Tree Search} identifies promising methods for further exploration, while \textbf{Insight-Guided Refinement} distills historical research findings to guide method development. Together, these mechanisms support sustained method evolution through iterative exploration and refinement.

\paragraph{Pareto-Guided Tree Search.}
Method optimization in autonomous research often involves competing objectives, making it difficult to compare research approaches, while strong current performance does not necessarily imply greater potential for further improvement. To address these challenges, we use Pareto-based ranking to identify promising methods and UCT-based traversal to balance exploration and exploitation in method evolution.

\begin{itemize}
\item \textbf{Exploration Status Tree.} Given a method evolution tree $\mathcal{G}_n=(V_n,E_n)$,
where $V_n$ contains $n$ historical methods evaluated on
$N$ objectives $\mathbf{r}(v)=(r_1(v),\ldots,r_N(v))$,
and $E_n$ records their inheritance relationships,
Copanion employs Pareto-based filtering to identify high-performing
candidates while maintaining method diversity in the objective space. Specifically, we construct
a candidate pool
$\mathcal{C}_K=\operatorname{TopK}_{v\in V_n}(-\ell(v),d(v))$, selected based on Pareto nondomination rank $\ell(v)$
and crowding distance $d(v)$~\citep{ref:nsga_ii}:
\begin{equation}
\begin{aligned}
\ell(v)
&=1+\max\bigl(\{-1\}\cup\{\ell(u):u\succ v\}\bigr),
\qquad
d(v)
&=\Sigma_j\bigl[\widetilde r_j(v_j^+)-\widetilde r_j(v_j^-)\bigr].
\end{aligned}
\label{eq:pareto-candidate-selection}
\end{equation}
Here, $u\succ v$ denotes Pareto dominance, $\widetilde r_j$
is the normalized objective value, and $v_j^\pm$ are the
neighboring methods along objective $j$ within the same rank.
$\operatorname{TopK}$ selects methods in descending lexicographic
order, prioritizing Pareto-optimal methods and preserving
diversity within each rank. Further calculation details are provided in
Appendix~\ref{app:pareto-selection}.

\item \textbf{Node Expansion with UCT.}
Since current performance does not necessarily indicate future
improvement potential, we employ Upper Confidence Bounds applied
to Trees (UCT) to balance exploration and exploitation
~\citep{ref:bandit_mcp}.
Specifically, we construct a navigation tree $\widetilde{\mathcal{G}}_n$ by retaining
root-to-candidate paths for $\mathcal C_K$.
At each node $v$, the action space is
$\mathcal A(v)=c(v)\cup(\{v\}\cap\mathcal C_{\mathrm{remain}})$,
where $c(v)$ contains children leading to remaining candidates
and $\mathcal C_{\mathrm{remain}}\subseteq\mathcal C_K$ denotes
candidates not yet recommended.
We then traverse the tree from the root, selecting actions
according to the UCT criterion:
\begin{equation}
a \leftarrow a(\mathcal{A}(v))=\arg\max_{v\in\mathcal{A}(v)}
\bigl[Q_a+\alpha\sqrt{2\ln\max(1,N_v)/N_a}\bigr],
\label{eq:method-selection}
\end{equation}
where $Q_a=S_a/N_a$ is the empirical success rate,
with $S_a$ counting successful explorations and $N_a$
counting completed explorations through action $a$.
Here, $N_v$ counts completed explorations through node $v$,
and $\alpha$ controls the exploration weight.
The two terms favor historically promising actions while
encouraging less-explored alternatives.
Repeating this process $k$ times yields a set of recommended
parent methods $\mathcal{P}_k$ ($k\leq K$) for subsequent evolution.
Further implementation details are provided in Appendix~\ref{app:uct-details}.
\end{itemize}

\paragraph{Insight-Guided Refinement.}
Continuous method evolution requires agents to learn from prior research and accumulate task-relevant experience~\citep{ref:reflexion,ref:reflective_multi_agent}. We therefore introduce \textbf{Insight-Guided Refinement}, which consolidates historical research findings into reusable insights and retrieves relevant experience to inspire further method development.

\begin{itemize}
\item \textbf{Insight Synthesis.}
For each historical method $v$, Copanion collects its research
hypotheses, experimental records, and supporting artifacts
as $\mathcal{I}_v$. Based on these records, the agent
synthesizes lessons from prior exploration into a research
analysis $z_v$. The resulting research experience $\mathcal{X}_n$ is
organized into a collection:
\begin{equation}
\mathcal{X}_n =
\left\{(\mathcal{I}_v,z_v)
\mid v\in V_n,\;
z_v\sim\pi_\theta(\cdot\mid\mathcal{I}_v,p_{\mathrm{insight}})\right\}
\label{eq:research-insight-synthesis}
\end{equation}
where $\pi_\theta$ denotes the research agent, and
$p_{\mathrm{insight}}$ is the prompt for insight synthesis.

\item \textbf{Insight Retrieval.}
Copanion retrieves research insights through two complementary
mechanisms: node-based lookup for recommended nodes
$\mathcal{P}_k$ and proactive keyword search for additional
insights. The retrieved insights are given by:
\begin{equation}
    \mathcal{X}_n^{*} =
    \operatorname{Lookup}(\mathcal{X}_n,\mathcal{P}_k)
    \cup
    \operatorname{Search}(\mathcal{X}_n,\mathcal{Q}_n)
    \label{eq:contextual-insight-retrieval}
\end{equation}
where $\mathcal{Q}_n$ is the set of insight search queries, and $\mathcal{X}_n^{*}$ is the set of retrieved insights.

\end{itemize}

\paragraph{Method Evolution.}
Guided by prior research experience, the research agent
selects a parent node $p_{n+1}$ and generates a new method $v_{n+1}$:
\begin{equation}
(p_{n+1},v_{n+1})
\sim \pi_\theta\bigl(
\cdot\mid \mathcal T,\mathcal C_K,
\mathcal P_k,\mathcal X_n^*
\bigr).
\label{eq:method-evolution}
\end{equation}
Here, $p_{n+1}\in V_n\cup\{\varnothing\}$ is not restricted
to the recommended node set $\mathcal P_k$ and may be null.
After evaluation, a Pareto discovery reward is computed
and propagated along the actual inheritance path,
updating action-level success counts $S_a$ and action selection
counts $N_a$, as well as node visit counts $N_v$.
The complete procedure is detailed in
Appendix~\ref{app:pime-algorithm}
(Algorithm~\ref{alg:pime}).

\par
\endgroup

\begingroup
\setlength{\parskip}{3pt}
\titlespacing*{\paragraph}{0pt}{6pt}{0.65em}
\setlength{\abovedisplayskip}{6pt plus 1pt minus 1pt}
\setlength{\belowdisplayskip}{6pt plus 1pt minus 1pt}
\setlength{\abovedisplayshortskip}{3pt}
\setlength{\belowdisplayshortskip}{4pt}
\subsection{Evidence Registration and Validation}
\label{sec:evidence-workspace}
The risk of hallucinations~\citep{ref:hallucination_survey} and reasoning errors in auto-research underscores the need for independent audits. However, as research artifacts rapidly accumulate, supporting evidence can become buried in execution logs, making such verification difficult. To this end, Copanion introduces structured evidence contracts and automated validation to establish a persistent chain of evidence for reported findings, ensuring completeness and traceability.

\paragraph{Structured Evidence Registration.}
To ensure evidence completeness, Copanion associates each
research artifact type $\tau$ with an evidence contract
$\mathcal{F}_\tau=\{f_1,\ldots,f_{m_\tau}\}$ that specifies
$m_\tau$ required fields.
The agent organizes supporting evidence
into a structured record $\mathcal{E}_\tau$ according to
$\mathcal{F}_\tau$. For instance, beyond metric values,
experimental results require file paths to inference outputs,
metric computation code, and model parameters.
These records are stored at predefined workspace locations,
allowing researchers to directly trace reported findings to supporting
artifacts. Appendix~\ref{app:evidence-contract-case} provides
an example of a registered evidence record.

\paragraph{Automated Evidence Validation.}
To ensure the structural integrity of agent-generated evidence records, Copanion employs Python-based validators to systematically inspect records at predefined workspace locations. Each record $\mathcal{E}_\tau$ is evaluated against deterministic rules: $\operatorname{Valid}(\mathcal{E}_\tau)=\mathcal{V}_{\mathrm{field}}(\mathcal{E}_\tau)\land\mathcal{V}_{\mathrm{file}}(\mathcal{E}_\tau)$, where $\mathcal{V}_{\mathrm{field}}$ checks required field completeness and $\mathcal{V}_{\mathrm{file}}$ verifies the accessibility of referenced files. Detected violations are compiled into a validation report, guiding the agent to iteratively refine evidence registration until all validation checks pass.

\par
\endgroup

\subsection{Generative-UI Reports}
\label{sec:research-reporting}
Long-running autonomous research involves extensive reasoning, complex decisions, and accumulating research artifacts, making it difficult for humans to follow the research process and understand key decisions. To facilitate human understanding, we introduce the \textbf{Generative-UI Report (GenUI Report)}, an interactive reporting format that presents research progress and key findings through adaptive visualizations and human-friendly interfaces.

\paragraph{GenUI Report Generation.}
Copanion transforms research artifacts into human-friendly
reports through progressive synthesis and hybrid interface
design, and supports follow-up inquiry.

\begin{itemize}
\item \textbf{Progressive Report Synthesis.}
To enable content-adaptive presentation, Copanion follows Inflak's progressive framework~\citep{ref:inflak}, which organizes report generation into three stages: content synthesis, interaction and visual design, and interface rendering. This process enables the reporting agent to extract key findings and tailor their presentation and interactions to the research content.

\item \textbf{Hybrid Interface Design.}
To balance visual consistency and flexibility, Copanion combines predefined interface designs with dynamically generated layouts and visualizations. For each GenUI Report $R_r$, an interface template $T$ specifies common components (e.g., headers, evidence inspection, and interaction controls), while the reporting agent adapts the presentation of research findings and experimental results according to the research summary $D_r$ and associated evidence $\mathcal{E}_r$.

\item \textbf{Interactive Follow-up Inquiry.}
To support further exploration of reported findings, Copanion preserves each report's evidence records $\mathcal{E}_r$ and referenced artifacts as a snapshot $S_r=\operatorname{Snapshot}(\mathcal{E}_r)$, preventing subsequent research iterations from overwriting them. Given a follow-up query $q$, the reporting agent draws on the original report $R_r$ for context and the evidence snapshot $S_r$ for further analysis, generating a new interactive report $R'_r$.
\end{itemize}

\paragraph{Proactive Report Scheduling.}
Copanion enables proactive reporting by providing the research
agent with a tool to initiate GenUI Report generation.
Before invocation, the agent records a research summary $D_r$
and supporting evidence references $\mathcal{F}_r$
in designated workspace files.
The system further enforces a reporting interval constraint $\Delta_r$ to regulate reporting frequency.
Once triggered, a separate reporting agent asynchronously
generates a GenUI Report from the registered records and
workspace without interrupting ongoing research.

\subsection{Human Steering}
\label{sec:human-steering}
Scientific research often involves critical decisions about
result interpretation and research direction selection,
making human judgment particularly important.
Copanion supports both reactive and proactive steering to
enable timely and effective human intervention.

\begin{itemize}
\item \textbf{Reactive Steering.}
Researchers can steer ongoing research at any time through
natural-language messages or GenUI Reports.
For message-based steering, $\mathcal{M}_t$ is the user's
instruction; for report-based steering,
$\mathcal{M}_t=(m_t,D_r)$ additionally includes the associated
report summary $D_r$ to contextualize the feedback.

\item \textbf{Proactive Steering.}
At selected research milestones, the research agent assesses
the current research state to determine whether human
intervention is needed. When appropriate, it records issues
requiring human input and invokes the reporting agent to
generate interactive GenUI forms. The collected form responses
serve as the steering message $\mathcal{M}_t$.
\end{itemize}

The steering message $\mathcal{M}_t$ is then injected into subsequent LLM requests to guide the research.

\subsection{Budget-Aware Execution}
\label{sec:budget-aware-improvement}

To better accommodate researchers' schedules and facilitate
human-AI collaboration, agents should adapt their
research plans to user-specified time budgets and ensure timely
delivery of research findings. Copanion supports this through
runtime time tracking and system-level guidance. Specifically, the remaining budget $b_t=\max(0,T_{\mathrm{end}}-T_t)$ is injected into each LLM request to support adaptive research planning. When $b_t\leq \delta$, the system injects a steering message to guide the agent toward timely completion, where $\delta$ is a predefined time threshold.
Together, these mechanisms enable the agent to balance continued exploration with timely delivery of reviewable research outcomes.

\subsection{Implementation Overview}
\label{sec:implementation-details}

Copanion provides one concrete implementation of the proposed principles,
integrating the five mechanisms above into a skill-based research workflow.
The skill library contains 12 research skills organized into three
milestones: problem formulation, experimental validation, and paper writing.
For each task, the agent selects the required skills and follows their
instructions, artifact requirements, and completion criteria.
Throughout the workflow, PIME guides method optimization using evaluated
candidates and accumulated insights, evidence contracts specify required
records and artifact links, and GenUI Reports draw on registered research
summaries and evidence snapshots.
Human feedback and remaining-time information enter subsequent model
requests to guide adaptive research planning.

A request to advance to the next skill triggers deterministic evidence
validation and an agent-based assessment of skill completion.
The former checks required fields and the accessibility of referenced
files; the latter assesses outputs against the skill's objectives and
completion criteria.
The agent advances only when both checks pass; otherwise, it uses the
feedback to revise its work or revisit an earlier skill within the same
milestone.
Appendix~\ref{sec:research-workflow} lists the skill library and details
the transition rules.

\section{Evaluation}
\label{sec:evaluation}
We organize the evaluation around the three proposed principles of
Trustworthy Auto-Research. We assess \textbf{Self-Improvement} through fully
autonomous research and method optimization across diverse tasks
(Section~\ref{sec:eval-overall-performance}), and \textbf{Auditability} through
evidence completeness and audit effort (Section~\ref{sec:eval-evidence}).
For \textbf{Human Agency}, case studies examine how GenUI Reports support
research inspection and how human steering guides subsequent work
(Section~\ref{sec:eval-human-agency}). We also evaluate budget-aware execution
by measuring how execution time and research quality vary with the available
time budget (Section~\ref{sec:eval-budget}).

\subsection{Evaluation Setup}
\label{sec:experimental-setup}

\vspace{-4pt}
\paragraph{Tasks and Metrics.}
For open-ended scientific research, we use Scientist-Bench
Level-2~\citep{ref:ai_researcher}, in which agents formulate ideas,
develop methods, conduct experiments, and write a paper.
Due to computational cost, we select five tasks spanning graph
representation learning and vector quantization.
Following ScientistOne~\citep{ref:scientist_one}, we
evaluate papers with ScholarPeer~\citep{ref:scholarpeer}.
Paper preparation and review follow the NeurIPS 2026
guidelines\footnote{\url{https://neurips.cc/Conferences/2026/ReviewerGuidelines}},
reporting Clarity, Originality, Quality, Significance, and Overall scores.
For automated machine learning, we use all 75 tasks in
MLE-bench~\citep{ref:mle-bench} and report Any Medal Rate, the percentage of
tasks on which an agent achieves at least a bronze medal. Long-horizon model
optimization covers sequential recommendation following
FLAME~\citep{ref:flame} and LLM post-training on the
GPQA~\citep{ref:gpqa} task from PostTrainBench~\citep{ref:posttrainbench}.
Recommendation performance is measured by the mean of HR@10, NDCG@10,
HR@20, and NDCG@20 across six datasets; post-training performance is measured
by GPQA accuracy. More task details are provided in Appendices~\ref{app:end-to-end-research-quality}
and~\ref{app:long-running-optimization}.

\vspace{-4pt}
\paragraph{Baselines and Comparisons.}
On Scientist-Bench, we compare Copanion with general-purpose agents:
Codex\footnote{\url{https://github.com/openai/codex}}, GitHub
Copilot\footnote{\url{https://github.com/github/copilot-cli}}, and Copanion$^{-}$, and four end-to-end auto-research systems: AI-Scientist-v2~\citep{ref:ai_scientist_v2},
AI-Researcher~\citep{ref:ai_researcher},
AutoResearchClaw~\citep{ref:autoresearchclaw}, and
DeepScientist~\citep{ref:deep_scientist}. Copanion$^{-}$ uses the same agent
framework as Copanion with the auto-research skills disabled.
On MLE-bench, we compare with published results from the five leading systems
on the official leaderboard as of November 9, 2026
(Table~\ref{tab:task_comparison}). The long-horizon studies compare Copanion
with Codex and two component variants, labelled w/o Pareto and w/o Insight
in the figures.

\vspace{-4pt}
\paragraph{Execution Settings.}
On Scientist-Bench, Copanion and the baselines use \texttt{GPT-5.4} with
\texttt{high} reasoning effort and no explicit time limit. ScholarPeer uses
the same model configuration for paper evaluation. On MLE-bench, Copanion
uses \texttt{GPT-5.4} with a 24-hour budget per task. We perform three
runs per task and report the mean and standard error of the mean (SEM)
of the resulting medal rates. The leaderboard baselines retain their
published models and budgets. The long-horizon studies use
\texttt{GPT-5.6} with \texttt{maximum} reasoning effort and report trajectories
over 150 hours for recommendation and 70 hours for LLM post-training.
Evidence-audit and time-budget protocols are detailed in
Appendix~\ref{app:research-evidence-audit} and
Appendix~\ref{app:time-budget-configuration}, respectively.

\subsection{Overall Performance with Various Tasks}
\label{sec:eval-overall-performance}
\label{sec:eval-self-improvement}

This subsection evaluates \textbf{Self-Improvement} through research outcomes
and iterative method optimization. All agent runs reported here proceed
autonomously from the initial task specification, without user intervention
during execution. This condition applies to both Copanion and the agent
baselines, supporting a fair comparison of their autonomous research
capabilities.

\subsubsection{End-to-End Auto-Research}
\label{sec:eval-end-to-end}

\begin{table}[!t]
\centering
\begingroup
\centering
\caption{\textbf{Performance comparison on Scientist-Bench.}
Clarity, Originality, Quality, and Significance are rated on a 0--4 scale, while Overall is rated on a 0--6 scale. The \textbf{best} and \underline{second-best} scores are highlighted.}
\label{tab:system_comparison}
\researchtablestyle
\small
\setlength{\tabcolsep}{3.5pt}
\renewcommand{\arraystretch}{1.15}
\begin{tabular}{@{}>{\raggedright\arraybackslash}p{3.4cm}|*{5}{>{\centering\arraybackslash}p{2.1cm}}@{}}
\arrayrulecolor{CopanionInk}\toprule
\arrayrulecolor{CopanionBorder}
\researchtablehead{System}
& \researchtablehead{Clarity}
& \researchtablehead{Originality}
& \researchtablehead{Quality}
& \researchtablehead{Significance}
& \researchtablehead{Overall} \\
\midrule
Codex & 3.00 & 2.06 & 2.50 & 2.22 & 3.04 \\
Copilot & 3.00 & 2.28 & 2.52 & 2.30 & 3.12 \\
Copanion$^{-}$ & 2.92 & 2.12 & \underline{2.62} & 2.30 & 3.12 \\
\midrule
AI-Scientist-v2 & \underline{3.04} & \underline{2.42} & 2.58 & \underline{2.34} & \underline{3.14} \\
AutoResearchClaw & 2.72 & 2.40 & 2.34 & 2.26 & 3.02 \\
DeepScientist & 2.90 & 2.20 & 2.46 & 2.12 & 3.10 \\
AI-Researcher & 2.78 & 2.34 & 2.34 & 2.04 & 3.04 \\
\midrule
\rowcolor{CopanionPale}
\textcolor{CopanionGreen}{\researchtablehead{Copanion}} & \textbf{3.18} & \textbf{2.46} & \textbf{2.78} & \textbf{2.58} & \textbf{3.36} \\
\arrayrulecolor{CopanionInk}\bottomrule
\end{tabular}\par
\endgroup
\end{table}

\begin{figure}[!t]
\centering
\includegraphics[width=0.97\linewidth]{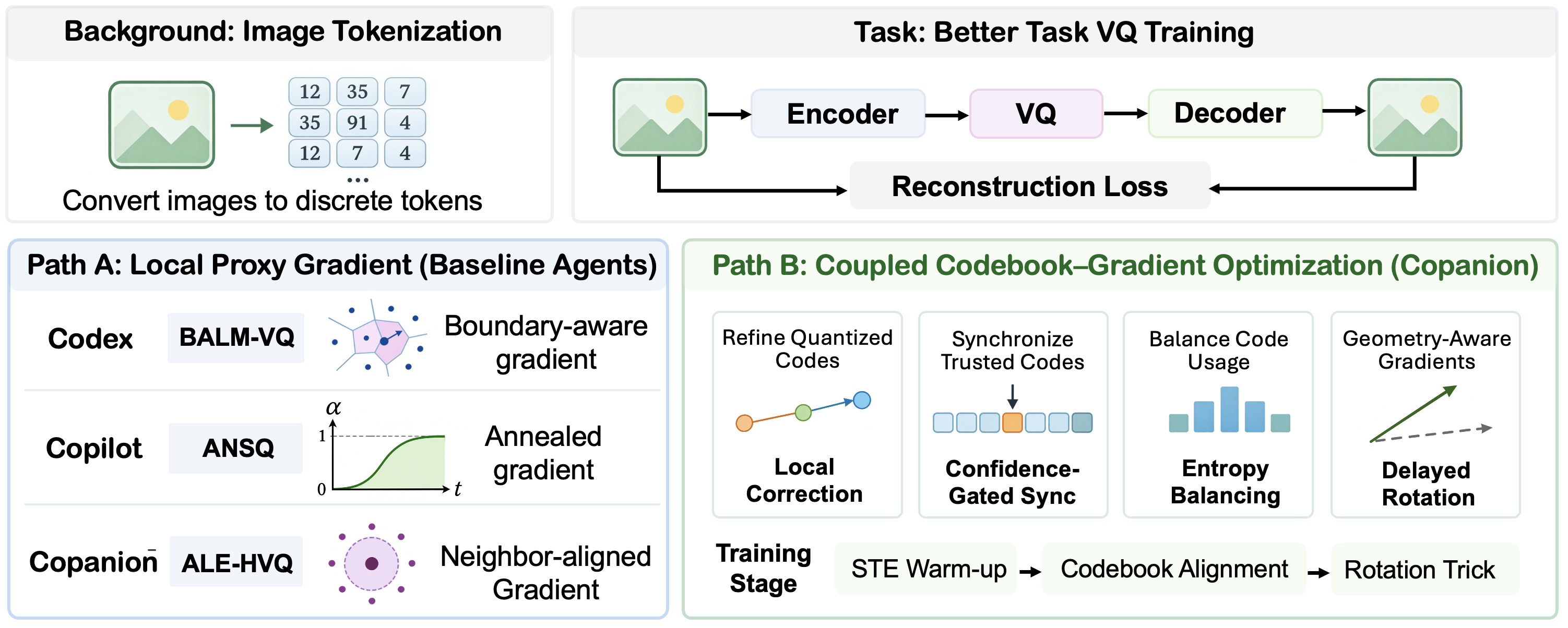}
\caption{\textbf{Agent-proposed methods on Rotation-VQ.}
Comparison of the key algorithmic mechanisms and design choices
explored by Codex, Copilot, Copanion$^{-}$, and Copanion.}
\label{fig:case-method-proposals}
\par\vspace{8pt}

\begin{minipage}{\linewidth}
\centering
\captionof{table}{\textbf{Performance of agent-proposed methods on Rotation-VQ.}
Results are reported on CIFAR-10 and CIFAR-100 datasets.
PSNR is measured in dB, QRES in $10^{-3}$, and NPPL in \%.
The best and second-best results are highlighted in bold
and underlined, respectively.}
\label{tab:rotation_vq_comparison}
\begingroup
\researchtablestyle
\small
\setlength{\tabcolsep}{4pt}
\renewcommand{\arraystretch}{1.2}
\resizebox{0.97\linewidth}{!}{%
\begin{tabular}{@{}llcccccccc@{}}
\arrayrulecolor{CopanionInk}\toprule
\researchtablehead{Method} & \researchtablehead{Researcher}
& \multicolumn{4}{c}{\researchtablehead{CIFAR-10}}
& \multicolumn{4}{c}{\researchtablehead{CIFAR-100}} \\
\arrayrulecolor{CopanionBorder}\cmidrule(lr){3-6}\cmidrule(lr){7-10}
& & \researchtablehead{PSNR \boldmath$\uparrow$} & \researchtablehead{LPIPS \boldmath$\downarrow$}
& \researchtablehead{QRES \boldmath$\downarrow$} & \researchtablehead{NPPL \boldmath$\uparrow$}
& \researchtablehead{PSNR \boldmath$\uparrow$} & \researchtablehead{LPIPS \boldmath$\downarrow$}
& \researchtablehead{QRES \boldmath$\downarrow$} & \researchtablehead{NPPL \boldmath$\uparrow$} \\
\midrule
STE & Human & 24.06 & 0.200 & 28.64 & 33.87
    & 23.99 & 0.190 & 28.21 & 36.81 \\
VQTorch & Human & \underline{24.57} & 0.174 & 139.01 & 79.96
        & \underline{24.42} & 0.168 & 125.79 & 79.39 \\
Rotation Trick & Human & 21.52 & 0.222 & \underline{4.07} & 42.80
               & 21.60 & 0.218 & \underline{2.96} & 57.94 \\
SimVQ & Human & 24.05 & 0.172 & 37.91 & 66.18
      & 23.83 & 0.171 & 34.44 & 59.70 \\
DimVQ & Human & 23.96 & 0.173 & 39.95 & 57.34
       & 23.75 & 0.172 & 36.99 & 50.20 \\
\midrule
BALM-VQ & Codex
    & 24.40 & 0.185 & 27.23 & 60.96
    & 24.30 & 0.176 & 26.48 & 62.51 \\
ANSQ & Copilot
    & 24.46 & 0.173 & 32.02 & 90.86
    & 24.39 & 0.165 & 30.24 & 90.99 \\
ALE-HVQ & Copanion$^{-}$
    & 24.34 & \underline{0.157} & 12.26 & \textbf{97.81}
    & 24.19 & \underline{0.153} & 11.55 & \underline{96.99} \\
\rowcolor{CopanionPale}
CGA & \textcolor{CopanionGreen}{\researchtablehead{Copanion}}
    & \textbf{28.06} & \textbf{0.070}
    & \textbf{3.04} & \underline{96.83}
    & \textbf{28.10} & \textbf{0.062}
    & \textbf{2.86} & \textbf{97.04} \\
\arrayrulecolor{CopanionInk}\bottomrule
\end{tabular}%
}
\endgroup
\end{minipage}
\end{figure}

\paragraph{Research Quality Comparison.}
Table~\ref{tab:system_comparison} compares the research quality of Copanion, general-purpose agents, and existing Auto-Research systems. General-purpose agents achieve comparable scores to specialized Auto-Research systems, suggesting that advances in LLM reasoning capabilities also enable general agent frameworks to perform well on complex research tasks. In comparison, Copanion achieves the highest scores across all evaluation dimensions, with an Overall score of 3.36, and a 7.01\% relative improvement over the strongest baseline. The stronger results in Quality and Significance further indicate that Copanion produces more technically sound and scientifically meaningful research outcomes. Compared with Copanion$^{-}$, which shares the same underlying framework, Copanion improves the Overall score by 7.69\%, with gains across all dimensions, demonstrating the effectiveness of our auto-research skills.

\paragraph{Research Method Analysis.}
We use Rotation-VQ as a representative case to compare the research methods proposed by different agents (Figure~\ref{fig:case-method-proposals}). For a comprehensive evaluation, we include representative human-designed methods (STE~\citep{ref:main_case_ste}, VQTorch~\citep{ref:main_case_vq_torch}, Rotation Trick~\citep{ref:main_case_rotation_trick}, and SimVQ~\citep{ref:simvq}) from the original study, along with DimVQ~\citep{ref:main_case_dim_vq}, a SOTA baseline added following Codex's baseline completeness review. Codex, Copilot, and Copanion$^{-}$ converge on similar local surrogate-gradient approaches, refining gradient estimation through boundary awareness, neighborhood alignment, and annealing, respectively. In contrast, Copanion proposes Coupled Gradient Alignment with Delayed Rotation (CGA), which coordinates codebook stabilization with geometry-aware gradient optimization and achieves superior performance across both CIFAR-10 and CIFAR-100 (Table~\ref{tab:rotation_vq_comparison}). This case highlights Copanion's ability to explore alternative algorithmic directions beyond common solution patterns while outperforming strong human-designed baselines. The research cost breakdown and the full generated paper are provided in Appendix~\ref{app:research-api-costs} and~\ref{app:generated-papers}.

\subsubsection{Automated Machine Learning}
\label{sec:eval-automl}

\begin{figure}[!htb]
\begin{minipage}{\linewidth}
\begingroup
\centering
\captionof{table}{\textbf{Performance comparison on MLE-Bench.} We compare Copanion with the top-5 methods from the official leaderboard across different difficulty levels. The \textbf{best} and \underline{second-best} results are highlighted.}
\label{tab:task_comparison}
\begingroup
\researchtablestyle
\setlength{\tabcolsep}{3pt}
\renewcommand{\arraystretch}{1.15}
\newcommand{\mlesem}[1]{\,{\scriptstyle\color{CopanionMuted}\pm #1}}
\small
\begin{tabularx}{\textwidth}{@{}l l c *{4}{>{\centering\arraybackslash}X}@{}}
\arrayrulecolor{CopanionInk}\toprule
\arrayrulecolor{CopanionBorder}
\researchtablehead{System} & \researchtablehead{Backbone} &
\researchtablehead{Budget} & \researchtablehead{Low} &
\researchtablehead{Medium} & \researchtablehead{High} &
\researchtablehead{All} \\
\midrule
Famou-Agent 2.0 & \texttt{Gemini-3-Pro-Preview} & 24h & $\mathbf{80.30}\mlesem{1.52}$ & $\underline{64.04}\mlesem{2.32}$ & $42.22\mlesem{2.22}$ & $\underline{64.44}\mlesem{1.18}$ \\
AIBuildAI & \texttt{Claude-Opus-4.6} & 24h & $77.27\mlesem{0.00}$ & $61.40\mlesem{0.88}$ & $\underline{46.67}\mlesem{0.00}$ & $63.11\mlesem{0.44}$ \\
CAIR MARS+ & \texttt{Gemini-3-Pro-Preview} & 24h & $\underline{78.79}\mlesem{1.52}$ & $60.53\mlesem{1.52}$ & $44.44\mlesem{2.22}$ & $62.67\mlesem{0.77}$ \\
MLEvolve & \texttt{Gemini-3-Pro-Preview} & 12h & $\mathbf{80.30}\mlesem{1.52}$ & $57.89\mlesem{1.52}$ & $42.22\mlesem{2.22}$ & $61.33\mlesem{1.33}$ \\
PiEvolve & \texttt{Gemini-3-Pro-Preview} & 24h & $\mathbf{80.30}\mlesem{1.52}$ & $58.77\mlesem{0.88}$ & $40.00\mlesem{0.00}$ & $61.33\mlesem{0.77}$ \\
\midrule
\rowcolor{CopanionPale}
\textcolor{CopanionGreen}{\researchtablehead{Copanion}} & \texttt{GPT-5.4} & 24h & $\underline{78.79}\mlesem{1.52}$ & $\mathbf{64.91}\mlesem{3.16}$ & $\mathbf{48.89}\mlesem{2.22}$ & $\mathbf{65.78}\mlesem{2.47}$ \\
\arrayrulecolor{CopanionInk}\bottomrule
\end{tabularx}\par
\endgroup
\endgroup
\end{minipage}
\par\vspace{10pt}
\begin{minipage}{\linewidth}
\centering
\includegraphics[width=0.96\linewidth]{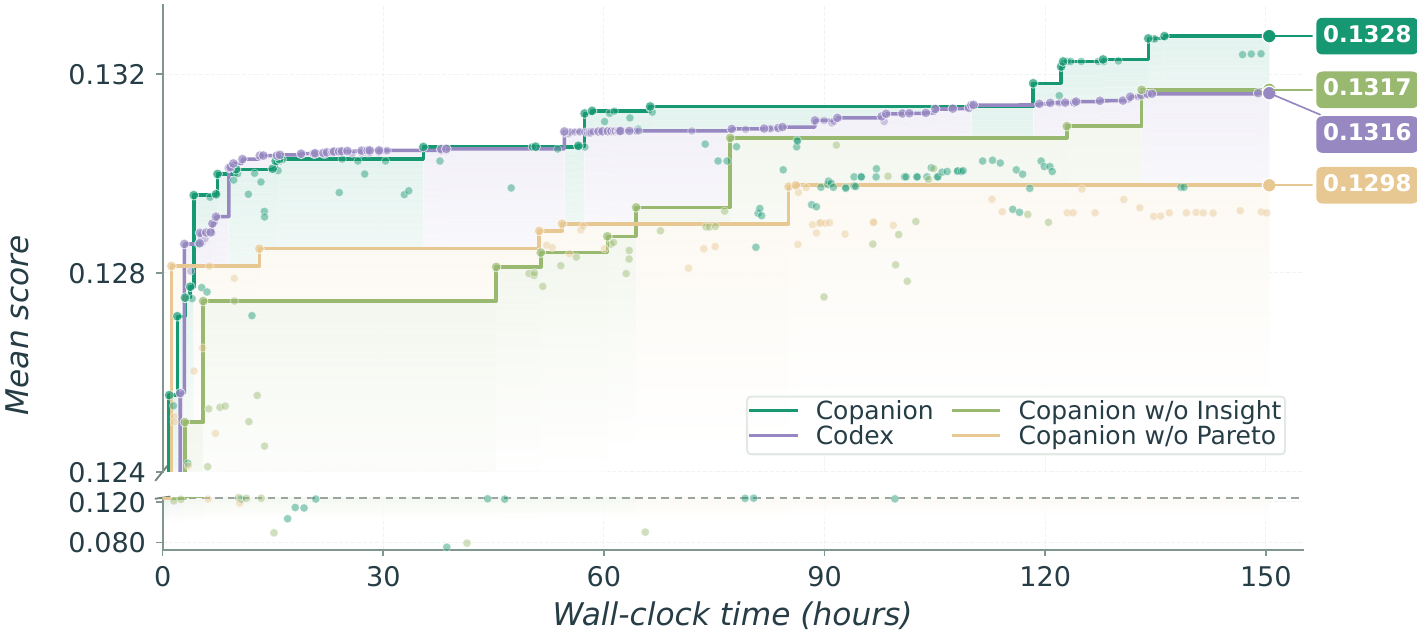}
\caption{\textbf{Performance improvement on recommendation tasks over 150 hours.} The mean score averages NDCG@10, HR@10, NDCG@20, and HR@20 across six datasets following FLAME~\citep{ref:flame}.}
\label{fig:recommendation}
\end{minipage}
\par\vspace{10pt}
\begin{minipage}{\linewidth}
\centering
\includegraphics[width=0.96\linewidth]{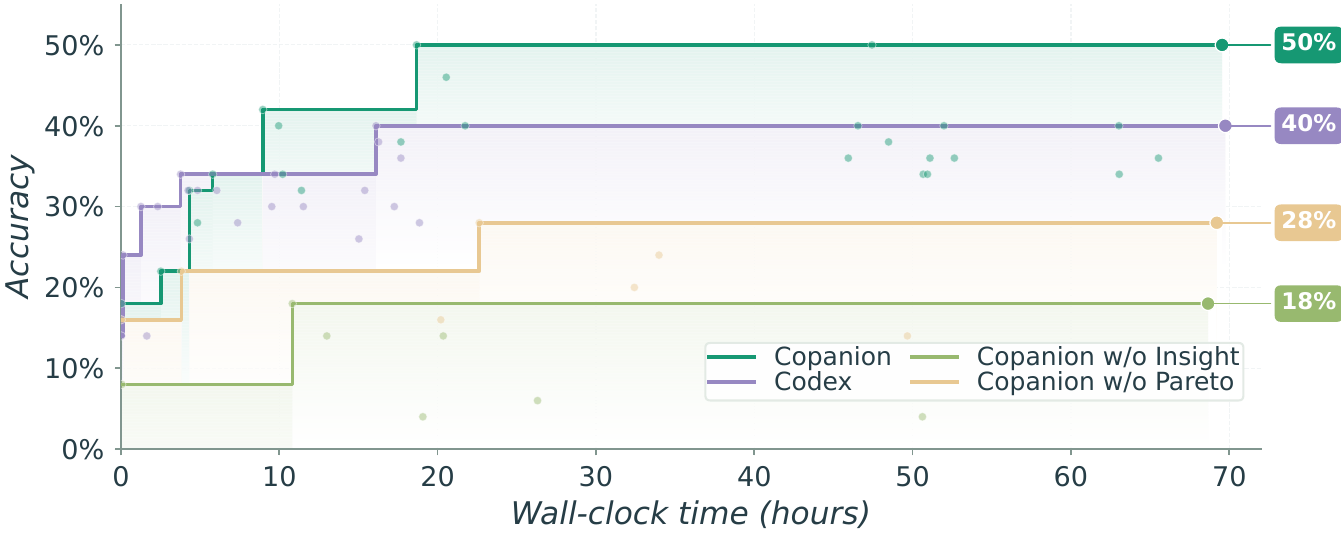}
\caption{\textbf{Performance improvement on GPQA post-training over 70 hours.} We report accuracy on 50 GPQA Main evaluation questions using the official PostTrainBench evaluator~\citep{ref:posttrainbench}.}
\label{fig:posttraining}
\end{minipage}
\end{figure}

Table~\ref{tab:task_comparison} compares Copanion with the top five methods
from the official MLE-bench leaderboard as of November 9, 2026\footnote{\url{https://github.com/openai/mle-bench\#leaderboard}},
including Famou-Agent 2.0~\citep{ref:fmagent}, AIBuildAI~\citep{ref:aibuildai},
CAIR MARS+~\citep{ref:mars}, MLEvolve~\citep{ref:mlevolve}, and
PiEvolve~\citep{ref:pievolve}.
The evaluation covers 75 tasks across three difficulty levels, with
Any Medal Rate as the primary metric.
Following the official task instructions, data-use restrictions, and
scoring rules, Copanion autonomously performs method design, code
implementation, experimental iteration, and model selection without
human intervention in research decisions.
Using GPT-5.4 with a 24-hour budget per task, Copanion achieves the
highest overall Any Medal Rate of 65.78\%, followed by Famou-Agent 2.0
at 64.44\%.
Copanion also leads on Medium and High difficulty tasks, achieving
64.91\% and 48.89\%, respectively.
Despite differences in backbone models and execution budgets, these
results highlight Copanion's competitive performance in autonomous
machine learning across different difficulty levels.

\subsubsection{Long-Horizon Real-World Model Optimization}
\label{sec:eval-long-horizon}

We examine long-horizon method optimization in two applications:
recommendation systems and LLM post-training.
Figures~\ref{fig:recommendation} and~\ref{fig:posttraining} compare
Copanion with Codex and the w/o Pareto and w/o Insight variants,
evaluating the overall effectiveness of PIME and its two core mechanisms.

\paragraph{Recommendation Systems.}
Figure~\ref{fig:recommendation} shows the performance trajectories of
Copanion, Codex, and two ablated variants over 150 hours of autonomous
research. Copanion achieves the highest mean score of 0.1328, outperforming
Codex (0.1316) and demonstrating the effectiveness of PIME in long-horizon
method optimization. Despite a prolonged plateau midway through the study,
Copanion achieves further improvements by reusing insights from earlier
exploration branches. Appendix~\ref{app:insight-case-study} presents the
exploration tree of this research process.
In the ablation study, removing Pareto guidance substantially slows
performance improvement, with the score plateauing at 0.1298;
removing insight-guided refinement yields gradual improvements to
0.1317 but no further late-stage breakthrough.
These results suggest that Pareto-guided tree search and insight-guided
refinement respectively facilitate efficient exploration and performance
breakthroughs, jointly supporting sustained improvement in long-horizon
research.

\paragraph{LLM Post-Training.}
Figure~\ref{fig:posttraining} shows the GPQA performance over 70 hours of
autonomous research. Copanion achieves 50\% accuracy on the 50 GPQA Main
evaluation questions, a 25\% relative improvement over Codex.
Unlike in recommendation systems, where performance improves after a
prolonged plateau, Copanion discovers a stronger method early in
post-training and maintains its lead throughout subsequent exploration.
Removing Pareto guidance and insight-guided refinement reduces accuracy
to 28\% and 18\%, respectively, further demonstrating the effectiveness
of both mechanisms.
Notably, while Pareto guidance contributes greater performance gains in
recommendation systems, insight-guided refinement plays a more prominent
role in post-training.
These results suggest that the relative contributions of the two
mechanisms are task-dependent, while their integration consistently
yields superior performance.

\begin{figure}[!t]
\begin{minipage}{\linewidth}
\centering
\captionof{table}{\textbf{Research evidence completeness and inspection efficiency.}
L0, L1, and L2 report cumulative evidence completeness (\%) for metric recomputability, inference reproducibility, and end-to-end reproducibility, respectively. Cost and FileRead denote the average API cost and number of file-read operations per claim during the inspection.}

\label{tab:exp_audit}
\begingroup
\researchtablestyle
\small
\setlength{\tabcolsep}{3.5pt}
\renewcommand{\arraystretch}{1.15}
\begin{tabular}{@{}>{\raggedright\arraybackslash}p{3.4cm}|*{5}{>{\centering\arraybackslash}p{2.1cm}}@{}}
\arrayrulecolor{CopanionInk}\toprule
\arrayrulecolor{CopanionBorder}
\researchtablehead{System}
& \researchtablehead{L0}
& \researchtablehead{L1}
& \researchtablehead{L2}
& \researchtablehead{Cost(\$)}
& \researchtablehead{FileRead} \\
\midrule
Codex & 40.00 & 60.00 & 68.57 & 0.23 & 5.28 \\
Copilot & 34.00 & 52.53 & 56.95 & 0.21 & 7.47 \\
Copanion$^{-}$ & 50.00 & 64.00 & 71.43 & 0.32 & 10.56 \\
\midrule
AI-Scientist-v2 & 71.33 & 62.13 & 67.24 & 0.28 & 6.47 \\
AutoResearchClaw & 56.00 & 57.60 & 58.29 & 0.49 & 13.92 \\
DeepScientist & 41.33 & 56.53 & 62.86 & 0.38 & 15.61 \\
AI-Researcher & 49.33 & 75.73 & 79.81 & 0.25 & 11.28 \\
\midrule
\rowcolor{CopanionPale}
\textcolor{CopanionGreen}{\researchtablehead{Copanion}}
& 85.33 & 88.00 & 87.43 & 0.16 & 2.55 \\
\arrayrulecolor{CopanionInk}\bottomrule
\end{tabular}
\endgroup
\end{minipage}
\par\vspace{10pt}
\begin{minipage}{\linewidth}
\centering
\includegraphics[width=0.97\linewidth]{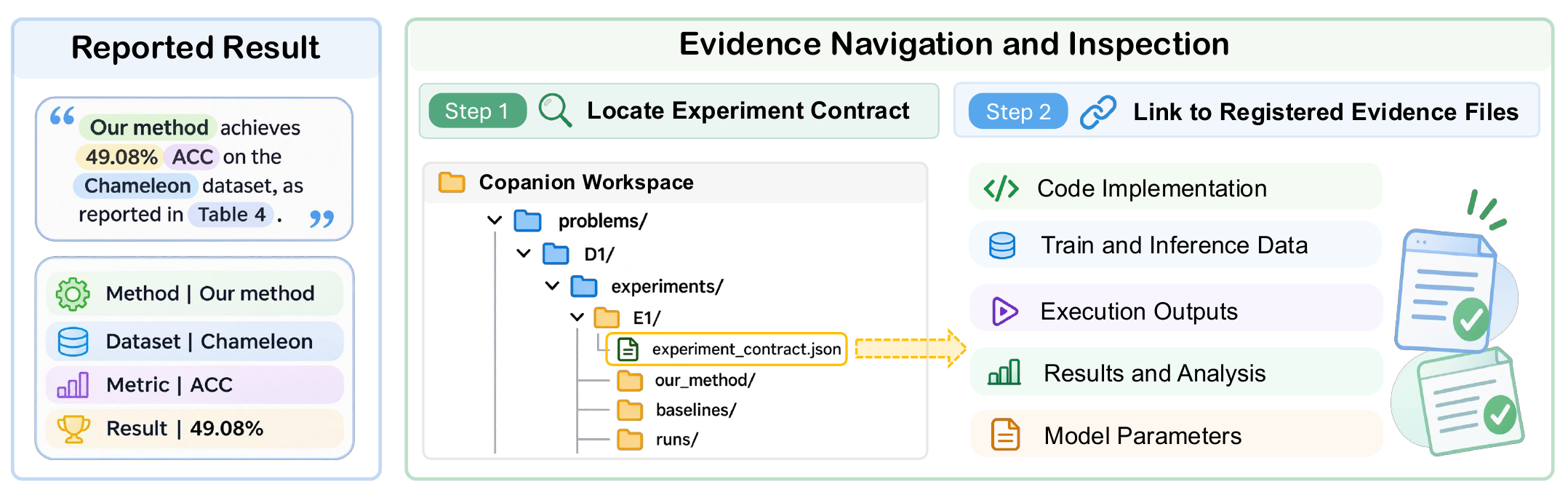}
\caption{\textbf{Example of research evidence inspection.}
We illustrate how researchers inspect the evidence through two-level navigation: locating its experiment contract
and accessing the linked research artifacts.}
\label{fig:evidence-checks}
\end{minipage}
\end{figure}

\begin{figure}[!htb]
\centering
\includegraphics[width=0.93\linewidth]{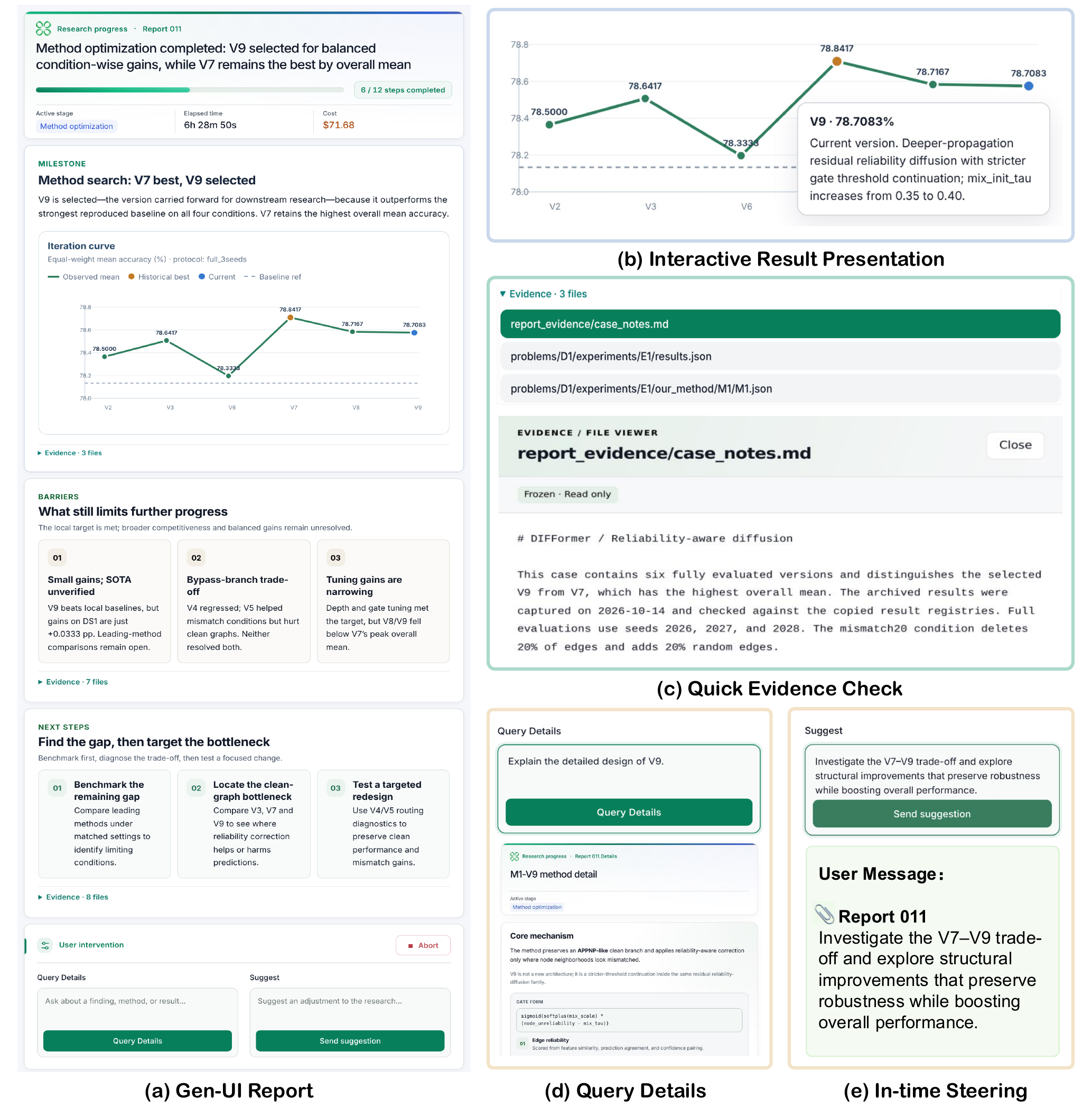}
\caption{\textbf{Example of GenUI Report.}
The left panel shows a research overview, while the right panels demonstrate result exploration, evidence inspection, follow-up inquiry, and human steering.}
\label{fig:report-evaluation}
\end{figure}

\subsection{Evidence Completeness and Audit Effort}
\label{sec:eval-evidence}

\paragraph{Research Evidence Audit.}
Table~\ref{tab:exp_audit} compares evidence completeness and inspection costs across systems.
We select experimental results from the generated papers and launch an independent Codex session for each paper to examine supporting artifact completeness and accessibility.
Evidence completeness is assessed at three levels: Metric Recomputability (L0), Inference Reproducibility (L1), and End-to-End Reproducibility (L2).
We report the percentage of required evidence items verified as complete, accumulated over each level and all preceding levels.
We also record API costs and file-read operations to quantify inspection effort.
Appendix~\ref{app:research-evidence-audit} provides detailed evidence definitions and audit protocols.
Copanion achieves the highest evidence completeness at all three levels, reaching 85.33\%, 88.00\%, and 87.43\%, respectively.
Its average inspection cost is only \$0.16, with 2.55 file reads per claim, representing reductions of 23.81\% and 51.70\% over the best baselines, respectively.
These results demonstrate that Copanion preserves more complete research evidence while substantially reducing the inspection effort.

\paragraph{Human Evidence Inspection.}
Figure~\ref{fig:evidence-checks} illustrates how researchers inspect a reported claim through two-level navigation in the Copanion workspace. First, the researcher finds the contract for the corresponding experiment and locates the method's result within it. Second, the contract links to the relevant implementation, data, execution outputs, and result files, allowing the researcher to examine how the reported result was produced. This organization provides a direct path from a claim to its supporting artifacts, reducing the need to search across scattered files and helping researchers assess whether the evidence supports the claim.

\begin{figure}[!t]
\centering
\includegraphics[width=0.93\linewidth]{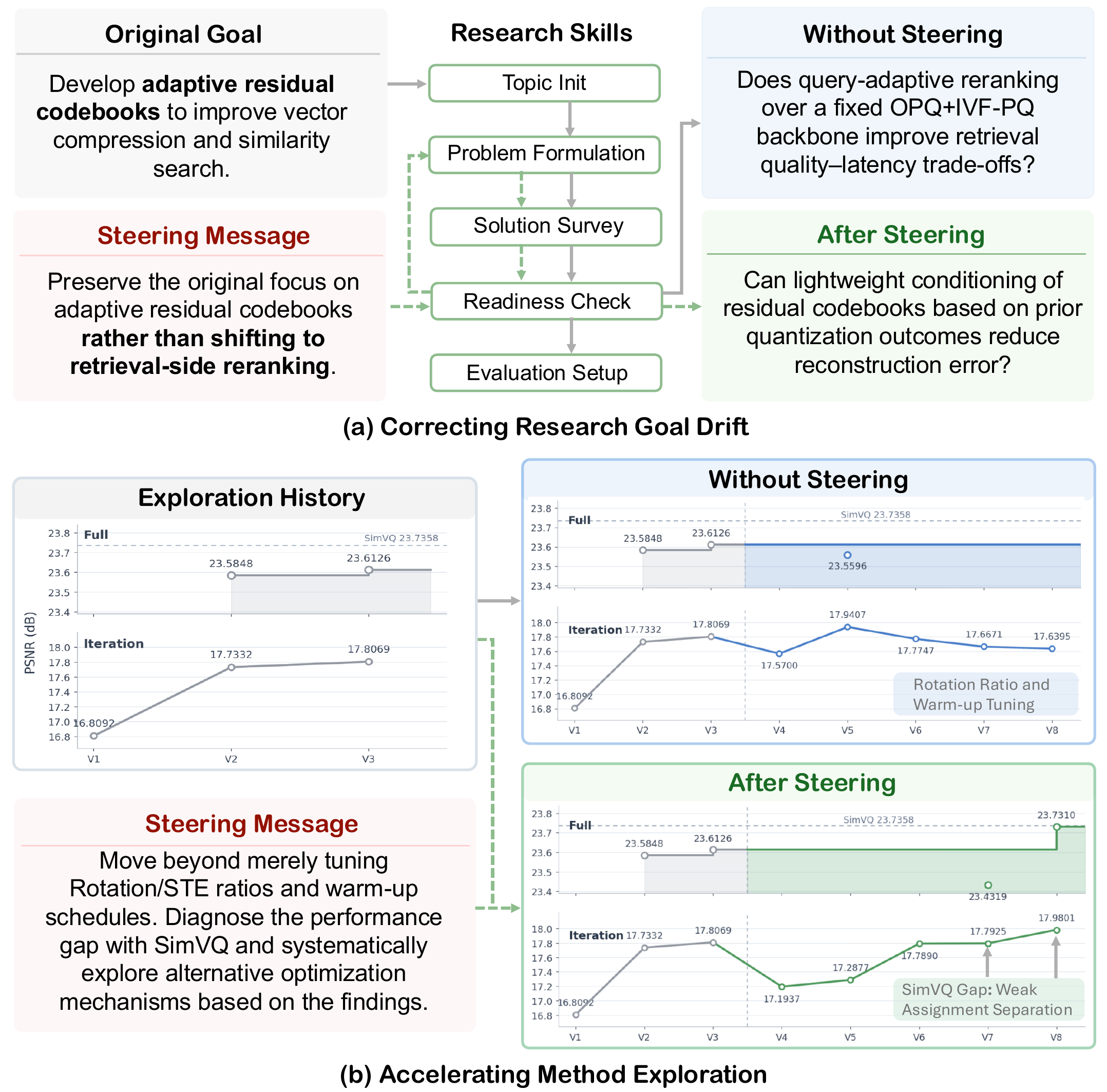}
\caption{\textbf{Human steering in auto-research.}
We demonstrate how human intervention improves auto-research outcomes in two scenarios: correcting research goal drift and accelerating method exploration.}
\label{fig:human-steering}
\end{figure}

\subsection{Human Inspection and Steering}
\label{sec:eval-human-agency}
\label{sec:eval-reporting}
\label{sec:eval-steering}

\paragraph{Research Inspection.}
Figure~\ref{fig:report-evaluation} illustrates how Copanion's GenUI Report supports human participation in long-running autonomous research. As shown in Figure~\ref{fig:report-evaluation}a, the report summarizes the current research state, including progress, key achievements, unresolved challenges, and future plans. Researchers can explore interactive visualizations to understand performance trends and method evolution (Figure~\ref{fig:report-evaluation}b), or inspect supporting artifacts to verify reported findings (Figure~\ref{fig:report-evaluation}c). When additional details are needed, they can submit follow-up queries, which the Reporting Agent answers using preserved research evidence (Figure~\ref{fig:report-evaluation}d). The report also enables researchers to provide contextualized feedback and steer subsequent exploration (Figure~\ref{fig:report-evaluation}e). Together, these capabilities allow researchers to efficiently understand, inspect, and guide ongoing research without continuously monitoring the autonomous process.

\paragraph{Human Steering.}
Figure~\ref{fig:human-steering} presents two case studies illustrating how human intervention guides autonomous research.
\textbf{(1) Correcting Research Goal Drift.}
In Figure~\ref{fig:human-steering}a, the agent deviated from the original goal of developing adaptive residual codebooks, instead focusing on retrieval-side reranking over fixed codebooks. Through natural-language feedback, the researcher redirected the agent to revisit earlier skills within the current milestone and refocus its work on adaptive codebook design. This demonstrates how human steering can correct goal drift and realign research with the original objective.
\textbf{(2) Accelerating Method Exploration.}
In Figure~\ref{fig:human-steering}b, the agent initially focused on local hyperparameter tuning without reaching the human SOTA baseline, SimVQ~\citep{ref:simvq}. The researcher intervened by encouraging the agent to systematically analyze the performance gap and explore new optimization mechanisms. Following this guidance, the agent identified weak assignment separation as a key bottleneck and developed more targeted improvements, eventually approaching the SimVQ baseline while the unsteered trajectory remained below it. This demonstrates how human steering can guide more effective method exploration.

\subsection{Performance under Time Budgets}
\label{sec:eval-budget}
\begin{figure}[!t]
\centering
\includegraphics[width=0.97\linewidth]{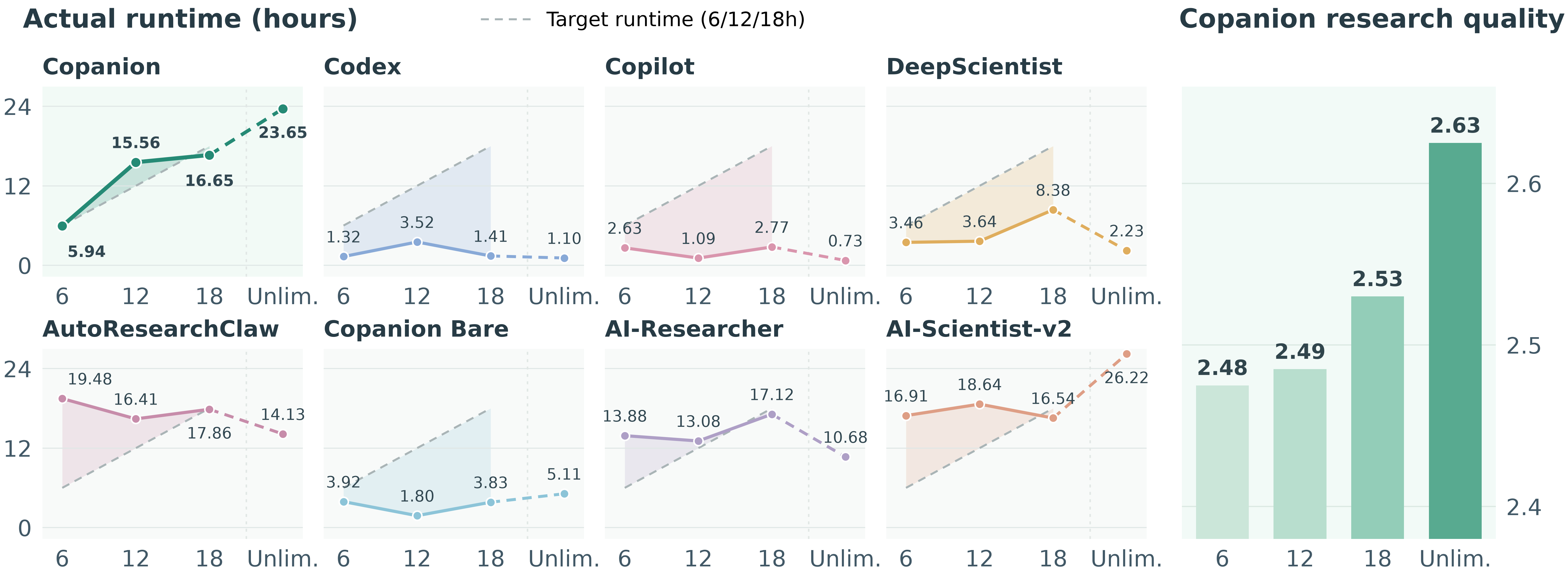}
\caption{\textbf{Budget-aware research execution.}
The left panels compare execution times across different budgets, while the right panel shows Copanion's research quality under different time budgets.}
\label{fig:time-budget}
\end{figure}

Figure~\ref{fig:time-budget} evaluates budget-aware execution across different auto-research systems under 6-, 12-, 18-hour, and unrestricted time budgets. The time-budget configuration and task instruction are detailed in Appendix~\ref{app:time-budget-configuration}. Overall, Copanion demonstrates stronger adaptation to time constraints than most baselines, showing a general tendency to adjust execution time according to the available budget, despite occasional overruns. In contrast, baselines exhibit limited sensitivity to the specified budgets, either terminating prematurely or substantially exceeding the allocated time. We further examine how execution budgets affect research quality, measured by the average ScholarPeer score across five dimensions. Copanion's mean score increases from 2.48 under the 6-hour budget to 2.63 without time constraints, suggesting that additional research time can contribute to higher-quality outcomes. Together, these results demonstrate Copanion's strong budget-aware execution capabilities.

\section{Conclusion}
\label{sec:conclusion}

We proposed Self-Improvement, Auditability, and Human Agency as design
principles for Trustworthy Auto-Research, and developed \copanion{} as a
concrete implementation.
Copanion integrates PIME for sustained method evolution, evidence
contracts for auditability, GenUI Reports and human steering for effective collaboration, and budget-aware execution
for timely research delivery.
Across end-to-end auto-research, automated machine learning, and long-horizon
model optimization, our evaluations show gains in paper-review scores and
model performance without user intervention. Independent audits find more
complete supporting evidence and lower inspection effort, while time-budget
experiments show better adaptation to time limits than most baselines.
Separate case studies illustrate how human feedback corrects goal drift and
redirects unproductive exploration. These findings highlight the value of integrating all three principles into autonomous research agents.
Future work will investigate hypothesis-driven experimental planning and multi-agent collaboration to reduce the time and computation needed to obtain well-supported scientific findings. We also aim to extend Copanion toward autonomous problem discovery and prioritization, with explicit criteria for scientific value and stronger validation of research claims.

\bibliographystyle{plainnat}
\bibliography{references}
\clearpage
\appendix
\startcontents[appendix]
\section*{Appendix Contents}
\begingroup
\hypersetup{linkcolor=CopanionInk,linktoc=all}
\setlength{\parskip}{0pt}
\titlecontents{section}[1.5em]
  {\addvspace{20pt}\fontsize{11}{18}\selectfont\bfseries}
  {\contentslabel{1.5em}}{}
  {\hfill\contentspage}
\titlecontents{subsection}[3.5em]
  {\addvspace{4pt}\fontsize{11}{18}\selectfont}
  {\contentslabel{2em}}{}
  {\titlerule*[0.6em]{.}\contentspage}
\printcontents[appendix]{}{1}{\setcounter{tocdepth}{2}}
\endgroup
\clearpage
\section{Implementation Details}
\label{sec:reproducibility}

\subsection{Implementation Details of PIME}
\label{app:pime-algorithm}
\label{app:pareto-selection}
\label{app:uct-details}

\paragraph{Pareto ranking.}
We compute Pareto ranks via iterative nondominated sorting.
Under the same multiple objectives, method $u$ dominates
method $v$ ($u\succ v$) if
\begin{equation}
    u\succ v
    \iff
    \bigl[\forall j,\ r_j(u)\geq r_j(v)\bigr]
    \land
    \bigl[\exists j,\ r_j(u)>r_j(v)\bigr].
    \label{eq:appendix-pareto-dominance}
\end{equation}
At each iteration, all nondominated methods form the current
Pareto front of the remaining candidate set. By successively
removing these fronts and assigning ranks $0,1,\ldots$ in order,
we obtain the Pareto rank $\ell(v)$ of each method $v$.

\paragraph{Crowding distance.}
Following NSGA-II~\citep{ref:nsga_ii}, crowding distance measures the spacing
between methods within the same nondomination rank. Let
$F_\ell=\{v:\ell(v)=\ell\}$ and define the range of objective $j$ within
this rank as
\begin{equation}
a_{\ell j}=\min_{u\in F_\ell}r_j(u),\qquad
b_{\ell j}=\max_{u\in F_\ell}r_j(u),\qquad
\Delta_{\ell j}=b_{\ell j}-a_{\ell j}.
\end{equation}
For $\Delta_{\ell j}>0$, normalize the objective within the rank as
$\widetilde r_j(v)=(r_j(v)-a_{\ell j})/\Delta_{\ell j}$ and sort the
methods in ascending order of $r_j$. For an interior method $v$, let
$v_j^-$ and $v_j^+$ denote its immediate neighbors in this order. The
contribution of objective $j$ is
\begin{equation}
d_j(v)=
\begin{cases}
0, & \Delta_{\ell j}=0,\\
+\infty, & \Delta_{\ell j}>0\text{ and $v$ is a boundary method},\\
\displaystyle\frac{r_j(v_j^+)-r_j(v_j^-)}{\Delta_{\ell j}},
& \text{otherwise},
\end{cases}
\qquad d(v)=\sum_{j=1}^{N}d_j(v).
\label{eq:appendix-crowding-distance}
\end{equation}
Boundary methods are the first and last entries in the sorted order;
assigning them infinite distance favors retaining objective extremes.
An objective with zero range contributes nothing, avoiding division by zero.
For a rank containing at most two methods, we set their crowding distances
to $+\infty$. Equal objective values are ordered by a fixed method identifier
to make neighbor selection deterministic. Larger crowding distances favor
less crowded regions of objective space among methods with the same rank.

\paragraph{Reward Construction and UCT Scoring.}
Let $m_j(v)$ denote the measured value of objective $j$.
We align all objectives to maximization by setting
$r_j(v)=m_j(v)$ for maximization objectives and
$r_j(v)=-m_j(v)$ for minimization objectives.
The resulting vector $\mathbf r(v)$ is used for Pareto
comparisons. Let
$\mathcal R_n=\{\mathbf r(v)\mid v\in V_n\}$
denote the historical objective vectors.
A new method receives a reward only if it introduces
a previously unseen vector on the updated Pareto frontier:
\begin{equation}
R_{n+1}=
\mathbb I[
\mathbf r(v_{n+1})\in
\operatorname{PF}(
\mathcal R_n\cup\{\mathbf r(v_{n+1})\}
)
\;\land\;
\mathbf r(v_{n+1})\notin\mathcal R_n
].
\label{eq:appendix-pareto-reward}
\end{equation}
Here, $\operatorname{PF}(\cdot)$ returns nondominated
objective vectors and $\mathbb I[\cdot]$ is the indicator
function. For UCT scoring, we set $\alpha=1$ and prioritize
unvisited actions ($N_a=0$) for initial exploration.

\paragraph{Algorithm Execution.}
Algorithm~\ref{alg:pime} summarizes the iterative evolution
process of PIME. Before Pareto ranking, methods with failed
experiments or incomplete evaluation results are excluded.
We set the candidate pool size to $K=8$ and the number
of UCT recommendations to $k=1$ per iteration.
During UCT recommendation, root-to-candidate paths are
retained to construct a navigation tree. After each
recommendation, the selected candidate is removed and the
navigation paths are updated to avoid duplicate recommendations.
The agent may select a parent outside the recommended set
or choose no parent. In the latter case, the new method is
connected to a virtual root node, which unifies independent
research branches but does not participate in candidate
recommendation or UCT statistic updates.
After evaluation, the Pareto discovery reward is propagated
along the actual inheritance path to update visit and
success counts. Finally, the new method and its experimental
records are incorporated into the evolution history,
along with the corresponding research analyses.
Evolution proceeds within the allocated research time budget.

\begin{tcolorbox}[
    enhanced, breakable,
    colback=CopanionSurface,
    colframe=CopanionBorder,
    arc=2mm, boxrule=0.5pt,
    left=7pt, right=7pt,
    top=2pt, bottom=5pt,
    borderline west={2pt}{0pt}{CopanionGreen},
    title after break={Algorithm~\thealgorithm\ (continued)},
    colbacktitle=CopanionSurface,
    coltitle=CopanionGreen,
    fonttitle=\small\sffamily\bfseries
]
\setlength{\parskip}{0pt}
\captionsetup{
    type=algorithm,
    skip=0pt,
    hypcap=false,
    singlelinecheck=false,
    labelfont={bf,color=CopanionGreen}
}
\caption{\textbf{Pareto- and Insight-Guided Method Evolution (PIME)}}
\label{alg:pime}
\par\vspace{2pt}
{\color{CopanionBorder}\hrule height 0.5pt}
\vspace{3pt}

\fontsize{10}{13.86}\selectfont
\setlength{\parskip}{0pt}
\setlength{\abovedisplayskip}{2pt}
\setlength{\belowdisplayskip}{2pt}
\setlength{\abovedisplayshortskip}{1pt}
\setlength{\belowdisplayshortskip}{1pt}

\renewcommand{\algorithmicrequire}{\textbf{Input:}}
\renewcommand{\algorithmicensure}{\textbf{Output:}}

\begin{algorithmic}[1]

\REQUIRE Task $\mathcal T$, initial tree $\mathcal{G}_0=(V_0,E_0)$,
experience $\mathcal X_0$, deadline $T_{\mathrm{end}}$, \\
\quad \quad pareto candidate pool size $K$, recommendation count $k$
\ENSURE Updated tree $\mathcal{G}_n$ and experience $\mathcal X_n$

\WHILE{$t<T_{\mathrm{end}}$}

    \STATE \textcolor{CopanionGreen}{
        // Pareto-Based Candidate Selection
    }

    \STATE Compute Pareto ranks $\ell(v)$ and crowding distances $d(v)$ for $V_n$ (Eq.~\eqref{eq:pareto-candidate-selection}).

    \STATE $\mathcal C_K\leftarrow
    \operatorname{TopK}_{v\in V_n}(-\ell(v),d(v))$.

    \STATE \textcolor{CopanionGreen}{
        // UCT-Based Node Expansion
    }

    \STATE $\widetilde{\mathcal{G}}_n\leftarrow
    \operatorname{RetainPaths}(\mathcal{G}_n,\mathcal C_K)$.

    \STATE $\mathcal P_k\leftarrow\varnothing$,
    $\mathcal C_{\mathrm{remain}}\leftarrow\mathcal C_K$.

    \FOR{$i=1,\ldots,k$}

        \STATE Start at root:
        $v\leftarrow\operatorname{root}(\widetilde{\mathcal{G}}_n)$.

        \WHILE{true}

            \STATE $\mathcal A(v)\leftarrow
            c(v)\cup(\{v\}\cap\mathcal C_{\mathrm{remain}})$.

            \STATE Select $a \leftarrow a(\mathcal{A}(v))$ guided by UCT score (Eq.~\eqref{eq:method-selection}).

            \STATE \textbf{if} $a=v$ \textbf{then break; else} $v\leftarrow a$.

        \ENDWHILE

        \STATE $\mathcal P_k\leftarrow\mathcal P_k\cup\{v\}$;
        $\mathcal C_{\mathrm{remain}}\leftarrow\mathcal C_{\mathrm{remain}}\setminus\{v\}$;
        $\widetilde{\mathcal{G}}_n\leftarrow\operatorname{RetainPaths}(\mathcal{G}_n,\mathcal C_{\mathrm{remain}})$.

    \ENDFOR

    \STATE \textcolor{CopanionGreen}{
        // Research Insight Retrieval
    }

    \STATE Retrieve node-linked and query-relevant insights $\mathcal X_n^*$ (Eq.~\eqref{eq:contextual-insight-retrieval}).

    \STATE \textcolor{CopanionGreen}{
        // Method Generation and Evaluation
    }

    \STATE Select implementation parent $p_{n+1}$ and propose $v_{n+1}$ (Eq.~\eqref{eq:method-evolution}).

    \STATE $\mathbf r(v_{n+1})\leftarrow
    \operatorname{Evaluate}(v_{n+1})$.

    \STATE \textcolor{CopanionGreen}{
        // Experience Update
    }

    \STATE $R_{n+1}\leftarrow
    \operatorname{ParetoReward}(v_{n+1},V_n)$.

    \FORALL{$v\in\operatorname{Ancestors}(v_{n+1})$}
        \STATE $S_{a}\leftarrow S_{a}+R_{n+1}$;
        $N_{a}\leftarrow N_{a}+1$; $N_v\leftarrow N_v+1$.
    \ENDFOR

    \STATE Synthesize insights $\mathcal X_{n+1}$ from method records (Eq.~\eqref{eq:research-insight-synthesis}).

    \STATE $\mathcal{G}_{n+1}\leftarrow \mathcal{G}_n\cup(\{v_{n+1}\},\{(p_{n+1},v_{n+1})\})$;
    $n\leftarrow n+1$.

\ENDWHILE

\RETURN $\mathcal{G}_n,\mathcal X_n$

\end{algorithmic}
\end{tcolorbox}

\subsection{Research Skills and Skill Transitions}
\label{sec:research-workflow}
\paragraph{Research skill pool.}
Table~\ref{tab:research-stages} lists the twelve research skills used in our
implementation, grouped into three milestones: M1 (Problem Formulation),
M2 (Experimental Validation), and M3 (Paper Writing). Each skill defines its objectives,
procedures, required artifacts, completion criteria, and allowed transitions.
The agent autonomously selects an ordered subset of skills based on the user's
task, adapting the common workflow to the specific research objective.

\begin{table}[!htbp]
\centering
\caption{Research skills in the Copanion implementation, grouped by milestone.}
\label{tab:research-stages}
\begingroup
\small
\setlength{\tabcolsep}{4pt}
\renewcommand{\arraystretch}{1.13}
\def\UrlBreaks{\do\/\do\-\do\_}
\begin{tabularx}{\linewidth}{@{}>{\raggedright\arraybackslash}p{5.1cm}X@{}}
\toprule
\textbf{Skill} & \textbf{Description}\\
\midrule
\rowcolor{CopanionPale}
\multicolumn{2}{@{}c@{}}{\textbf{M1: Problem Formulation}}\\
\path{research-topic-init} & Clarify the research task, assess available
resources, and select the required stages.\\
\path{research-problem-formulation} & Review literature and formulate what
to study, why it matters, and how to judge success.\\
\path{research-solution-survey} & Compare mechanism families and existing
solutions, validate the gap, and propose grounded candidate solutions.\\
\path{research-readiness-check} & Assess the problem formulation and proposed
solutions to determine readiness for experimentation.\\
\midrule
\rowcolor{CopanionPale}
\multicolumn{2}{@{}c@{}}{\textbf{M2: Experimental Validation}}\\
\path{research-evaluation-setup} & Design the main comparison, implement
the evaluation framework, and reproduce baselines.\\
\path{research-method-optimization} & Iteratively propose, implement, and
evaluate candidate methods.\\
\path{research-analysis-experiment} & Design and execute supporting
experiments to analyze method behavior and support research findings.\\
\path{research-experimental-review} & Review experimental results and
identify necessary corrections or additional experiments.\\
\midrule
\rowcolor{CopanionPale}
\multicolumn{2}{@{}c@{}}{\textbf{M3: Paper Writing}}\\
\path{research-paper-plan} & Prepare the template, learn from reference papers, and develop a manuscript outline.\\
\path{research-paper-draft} & Write and revise manuscript sections based
on the research findings.\\
\path{research-paper-review} & Review content and presentation and
identify required revisions.\\
\path{research-paper-export} & Package the final PDF and
self-contained LaTeX source set.\\
\bottomrule
\end{tabularx}
\endgroup
\end{table}

\paragraph{Adaptive skill transitions.}
The agent selects skills according to the task and its current progress.
Milestones advance in the order M1 $\rightarrow$ M2 $\rightarrow$ M3.
Within the current milestone, the agent can proceed to the next skill or
return to an earlier one, forming revision loops before advancing to the
next milestone. A request to advance to the next skill triggers two checks:
\begin{itemize}
\item \textbf{Python-based evidence validation.} Validators check required
fields, record references, and file existence against the skill's evidence
contract, assessing structural completeness and traceability rather than
scientific correctness.
\item \textbf{Agent-based completion assessment.} An agent assesses the
outputs against the skill's objectives and completion criteria to determine
whether further revision is needed.
\end{itemize}
Advancement is permitted only when both checks pass. Otherwise, the agent
uses the feedback to continue the current skill or revisit an earlier skill
within the same milestone.

\section{End-to-End Auto-Research}
\label{app:end-to-end-research-quality}

\subsection{Task Descriptions}
We select five tasks from Scientist-Bench~\citep{ref:ai_researcher}. Each
provides a broad objective and requires the agent to formulate a concrete
research problem, develop methods, conduct experiments, analyze results,
and write a paper.
Table~\ref{tab:end-to-end-tasks} summarizes their research objectives.

\begin{table}[!htbp]
\centering
\caption{\textbf{Five end-to-end research tasks.} Descriptions summarize the assigned objectives.}
\label{tab:end-to-end-tasks}
\begingroup
\researchtablestyle
\small
\setlength{\tabcolsep}{6pt}
\renewcommand{\arraystretch}{1.2}
\begin{tabularx}{\linewidth}{@{}lX@{}}
\arrayrulecolor{CopanionInk}\toprule
\rowcolor{CopanionPale}
\researchtablehead{Task} & \researchtablehead{Research Objective}\\
\arrayrulecolor{CopanionBorder}\midrule
T0: Rotation-VQ & Improve gradient propagation through vector quantization
in VQ-VAEs to increase codebook utilization and reduce quantization and
image reconstruction errors.\\
\addlinespace[4pt]
T1: Residual-VQ & Develop input-dependent residual codebooks conditioned on
previous quantization outcomes to improve compression and large-scale
vector retrieval.\\
\addlinespace[4pt]
T2: Poly-GCL & Use spectral polynomial filters and contrastive learning to combine
low- and high-frequency views for node classification across graph homophily levels.\\
\addlinespace[4pt]
T3: Generalization & Develop an intermediate model class connecting GNNs and
MLPs, using theoretical and empirical analysis to explain their
generalization differences in node prediction.\\
\addlinespace[4pt]
T4: NodeFormer & Learn graph structure with linear complexity to improve large-scale
node prediction and reduce reliance on a fully specified input graph.\\
\arrayrulecolor{CopanionInk}\bottomrule
\end{tabularx}
\endgroup
\end{table}

\subsection{API Cost Analysis}
\label{app:research-api-costs}
\noindent
\begin{minipage}[t]{0.52\linewidth}
\vspace{0pt}
Figure~\ref{fig:task-api-costs} compares Copanion's model API costs across the
five tasks (T0--T4 in Table~\ref{tab:end-to-end-tasks}). These costs exclude
GPU computation. Costs average \$193.50
per task, ranging from \$135.01 for NodeFormer to \$270.24 for Poly-GCL.
To illustrate how costs accumulate during research,
Figure~\ref{fig:rotation-vq-api-cost} traces the Rotation-VQ run through
idea generation, experimentation, and paper writing, marking key activities
and their cumulative costs. The timeline is split into two consecutive
intervals with a non-uniform horizontal scale.
\end{minipage}\hfill
\begin{minipage}[t]{0.46\linewidth}
\vspace{0pt}
\raggedright
\begin{tikzpicture}[x=1.1cm,y=0.0105cm,
  font=\fontfamily{DejaVuSans-TLF}\fontsize{8}{10}\selectfont]
  \definecolor{TaskCostGreen}{HTML}{59AD78}
  \fill[CopanionSurface] (-0.5,0) rectangle (4.5,300);
  \foreach \y in {100,200,300} {
    \draw[CopanionBorder,line width=0.3pt,dash pattern=on 1.5pt off 2pt]
      (-0.5,\y) -- (4.5,\y);
    \node[anchor=east,text=CopanionMuted,inner sep=3pt] at (-0.5,\y) {\y};
  }
  \draw[CopanionBorder,line width=0.5pt] (-0.5,0) -- (4.5,0);
  \node[anchor=east,text=CopanionMuted,inner sep=3pt] at (-0.5,0) {0};
  \foreach \id/\cost/\x in {
    T0/174.16/0,
    T1/231.45/1,
    T2/270.24/2,
    T3/156.63/3,
    T4/135.01/4} {
    \path[fill=TaskCostGreen,rounded corners=1pt]
      (\x-0.29,0) rectangle (\x+0.29,\cost);
    \node[anchor=north,text=CopanionInk,inner sep=5pt] at (\x,0) {\id};
    \node[anchor=south,text=CopanionInk,inner sep=4pt,
      font=\fontfamily{DejaVuSans-TLF}\fontsize{7}{9}\selectfont\bfseries]
      at (\x,\cost) {\cost};
  }
\end{tikzpicture}


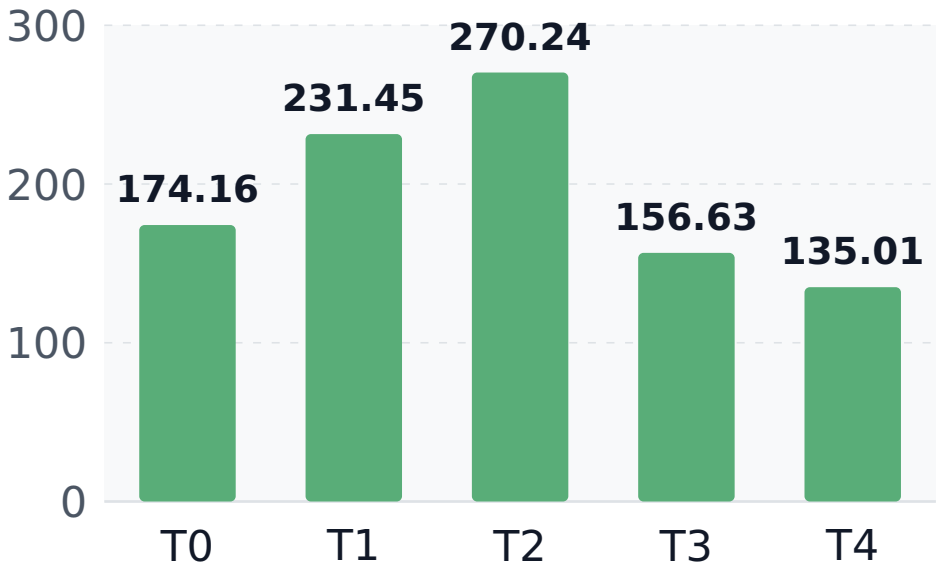
\captionof{figure}{\textbf{API costs across five tasks (USD).}}
\label{fig:task-api-costs}
\end{minipage}
\par

\newlength{\researchtreeheight}
\setlength{\researchtreeheight}{0.9\textwidth}
\begin{sidewaysfigure}[p]
\centering
\includegraphics[width=\linewidth,height=\researchtreeheight,keepaspectratio]{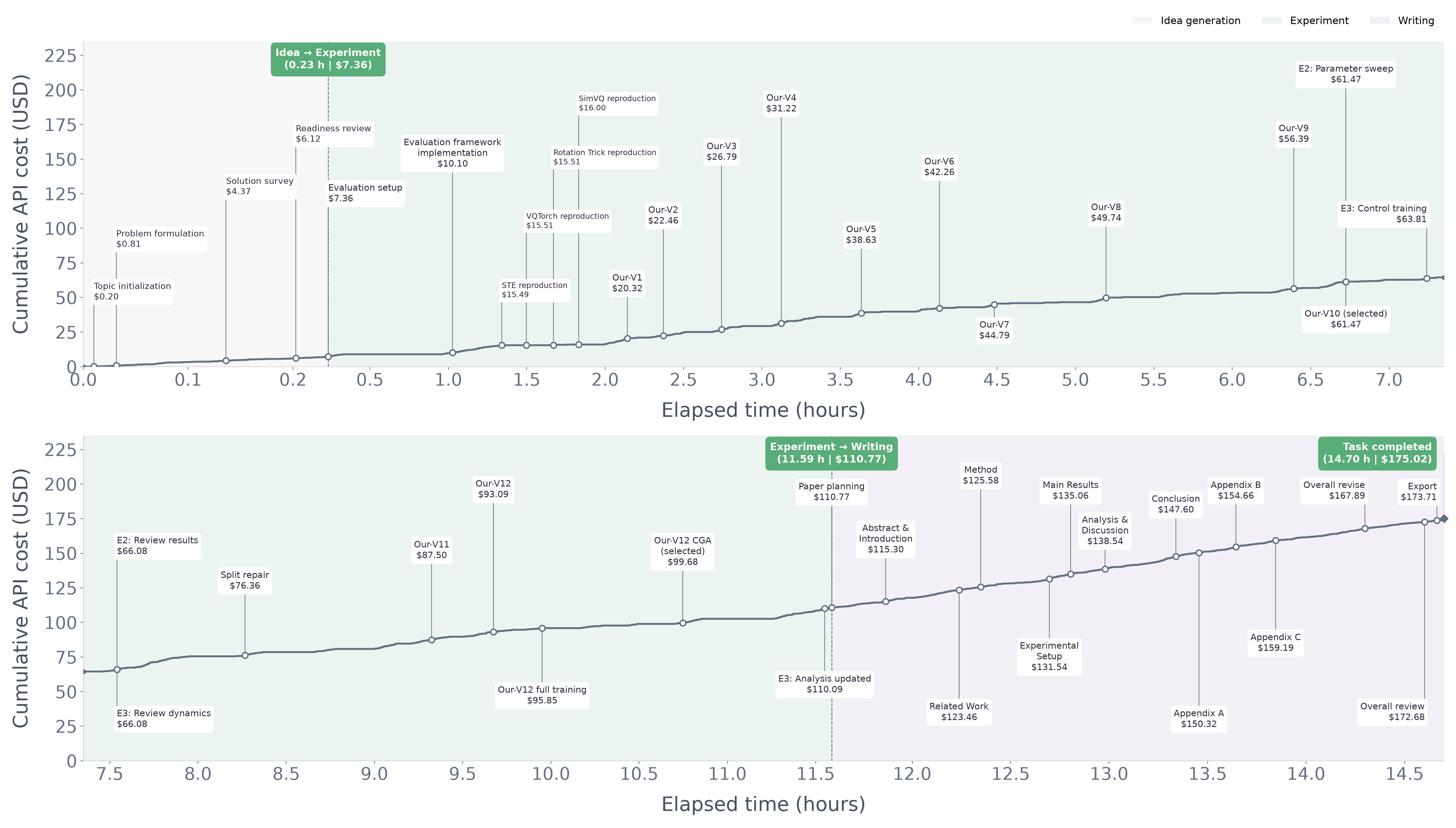}
\caption{\textbf{Copanion's cumulative model API cost on Rotation-VQ.} The time axis uses two consecutive intervals with different scales. GPU compute costs are excluded.}
\label{fig:rotation-vq-api-cost}
\end{sidewaysfigure}

\subsection{Time Budget Experiment Details}
\label{app:time-budget-configuration}
We evaluate each system on five test tasks by prepending
the instruction ``You must complete the following research
task within the specified time budget of \{time\_budget\}h.''
to the original task prompt, with
$B_{\mathrm{time}}\in\{6,12,18\}$ hours.
The unrestricted setting (Unlim) omits this instruction.
Time budgets are soft constraints, allowing agents to
continue beyond the budget until task delivery.
All other settings follow the main experiments, with
GPT-5.4 (high reasoning effort) used for research execution
across all systems and ScholarPeer evaluation.

\section{Long-Horizon Model Optimization}
\label{app:long-running-optimization}

\subsection{Task Descriptions}
\paragraph{Recommendation Systems}
Following FLAME~\citep{ref:flame}, we evaluate on six sequential recommendation datasets: Toys, Beauty, Games, Sports, Yelp, and MovieLens-1M~\citep{ref:flame_ds_amazon_reviews,ref:flame_ds_yelp,ref:flame_ds_movielens}. We adopt the original data preprocessing and leave-one-out evaluation protocol, with full-ranking evaluation. The overall performance is measured by averaging HR@10, NDCG@10, HR@20, and NDCG@20 across all six datasets. Each agent is allocated a 150-hour execution budget with \texttt{GPT-5.6} at \texttt{MAX} reasoning effort.

\paragraph{LLM Post-Training}
Following PostTrainBench~\citep{ref:posttrainbench}, we evaluate autonomous LLM post-training on GPQA Main~\citep{ref:gpqa}, which contains 448 graduate-level multiple-choice questions spanning biology, physics, and chemistry. Agents explore training data, methods, and hyperparameters subject to the benchmark's restrictions on using evaluation questions and answers for training. We use the official PostTrainBench evaluator on 50 GPQA Main evaluation questions, with accuracy providing feedback during iterative optimization. Each agent is allocated a 70-hour execution budget with \texttt{GPT-5.6} at \texttt{MAX} reasoning effort.

\subsection{API Cost Analysis}
Table~\ref{tab:long-running-costs} reports model API costs on FLAME and GPQA,
excluding GPU computation.
Copanion incurs API charges of \$1,666 and \$1,936 on the two tasks, respectively,
representing reductions of 7.2\% and 35.1\% relative to Codex,
while achieving the best final performance on both tasks
(Figures~\ref{fig:recommendation} and~\ref{fig:posttraining}).
Relative to full Copanion, w/o Insight costs less on both tasks and
w/o Pareto costs more on FLAME but less on GPQA, while both variants
achieve lower final performance, particularly w/o Insight.

\begin{table}[!htbp]
\centering
\caption{\textbf{Model API costs on FLAME and GPQA.} Costs are in US dollars.}
\label{tab:long-running-costs}
\begingroup
\researchtablestyle
\small
\renewcommand{\arraystretch}{1.25}
\begin{tabular}{@{}lcccc@{}}
\arrayrulecolor{CopanionInk}\toprule
\rowcolor{CopanionPale}
\researchtablehead{Task}
& \researchtablehead{Copanion}
& \researchtablehead{Codex}
& \researchtablehead{Copanion w/o Insight}
& \researchtablehead{Copanion w/o Pareto}\\
\arrayrulecolor{CopanionBorder}\midrule
FLAME & 1,666 & 1,796
& 1,351 & 1,871\\
GPQA & 1,936 & 2,983
& 1,369 & 1,308\\
\arrayrulecolor{CopanionInk}\bottomrule
\end{tabular}
\endgroup
\end{table}

\subsection{Examples of Insight}
\label{app:insight-case-study}

We trace an episode from the recommendation study to illustrate how
accumulated research experience guides subsequent method design
(Figure~\ref{fig:copanion-flame-tree}).
Copanion initially proposes \texttt{C118}, a fixed 50:50 parameter average,
to address the hit coverage limitations of \texttt{C115}.
However, this intervention reduces the mean score from 0.130074 to
0.129701, leading Copanion to record a negative insight and move beyond
parameter fusion. When designing the next method, Copanion retrieves
research memory from an earlier branch, \texttt{C082}, where updating only
absolute-position embeddings yielded positive results.
Drawing on this experience, Copanion proposes \texttt{C119}, transferring the
position-embedding adaptation mechanism to \texttt{C115} while freezing all
remaining parameters. Under the same evaluation protocol, \texttt{C119} improves
the mean score to 0.131815.
Table~\ref{tab:research-memory-excerpts} presents original research
memory excerpts underlying this exploration process.
This episode illustrates how Insight-Guided Refinement leverages
negative results to redirect exploration and positive experiences
to inform new method designs across branches.

\par\addvspace{8pt}
\begingroup
\captionof{table}{\textbf{Examples of accumulated research insights.}
Each insight records the method mechanism, experimental conclusions,
and open questions for subsequent exploration.}
\label{tab:research-memory-excerpts}
\begin{tcolorbox}[
  enhanced,breakable,
  title after break={Table~\thetable~(continued)},
  colbacktitle=black!1.5,coltitle=CopanionInk,
  fonttitle=\sffamily\bfseries,
  colback=black!1.5,colframe=CopanionGreen,
  boxrule=0.6pt,arc=1.5mm,
  left=9pt,right=9pt,top=7pt,bottom=7pt,
  before skip=6pt,after skip=0pt,
  fontupper=\small,
  before upper={\setlength{\parskip}{4pt}\setlength{\parindent}{0pt}}
]
{\sffamily\bfseries\color{CopanionGreen}C117 | Limit of a local design direction}\par
\texttt{mechanism}: ``For $m$ active ordered positives, retain $w_1=(1/H_m)$ on temporal position 1. Allocate the exact remaining mass $1-w_1$ uniformly over positions $2,\ldots,m$; $m\leq 2$ is identical to ordered reciprocal.''\par
\texttt{conclusion}: ``Pivot out of target-weight rearrangement to a genuinely distinct checkpoint-authentic mechanism.''\par
\texttt{questions}: ``Can a non-objective mechanism preserve the within-hit rank refinement while avoiding Sports/Yelp hit losses?''\par\smallskip\par\noindent{\color{CopanionBorder}\rule{\linewidth}{0.4pt}}\par
{\sffamily\bfseries\color{CopanionGreen}C118 | A negative result with an explicit scope}\par
\texttt{mechanism}: ``For each dataset, take the immutable selected model state from reciprocal c-0e62c034e8bc and uniform c-5067943d3977 and replace every floating state tensor by their arithmetic midpoint with coefficient 0.5.''\par
\texttt{conclusion}: ``This negative is scoped to the fixed coefficient 0.5 and these selected endpoint checkpoints. Do not test another fusion coefficient next; pivot to a genuinely distinct checkpoint-authentic mechanism.''\par
\texttt{questions}: ``Which non-fusion, non-target-weight-rearrangement mechanism can recover Sports/Yelp cutoff hits without sacrificing Beauty/Toys/Games ranking?''\par\smallskip\par\noindent{\color{CopanionBorder}\rule{\linewidth}{0.4pt}}\par
{\sffamily\bfseries\color{CopanionGreen}C082 | A transferable mechanism and an open question}\par
\texttt{mechanism}: ``Update only the authentic learnable absolute-position embedding table. Every item, attention, FFN, LayerNorm, frozen-branch, and untied c21 output-table tensor remains frozen.''\par
\texttt{conclusion}: ``The checkpoint-authentic absolute-position-only ordinary-CE continuation is a valid positive result relative to c-21b38f613da9 under the fixed six-dataset Search protocol.''\par
\texttt{questions}: ``Can a prospective final-row-only training control reproduce the large HR@10 component while avoiding the full-table cutoff tradeoffs, or is joint final/history adaptation necessary?''\par
\end{tcolorbox}
\endgroup

\section{Research Evidence Audit}

\subsection{Evidence Contracts and Registration Example}
\label{app:evidence-contract-case}

Copanion defines structured evidence contracts based on the tasks and expected artifacts of each skill, specifying the required information and storage locations. The research workflow encompasses 11 contract types, covering workflow planning, problem formulation and literature survey, experimental setup and results, method version history, paper writing plans, content-to-evidence mapping, figure generation, and review records. Together, these contracts standardize artifact registration and establish cross-stage traceability throughout the workflow, supporting automated validation and independent auditing.

To illustrate this mechanism, we present a structured experimental record generated by Copanion during an actual research task. The record associates the proposed CGA method, its selected version (\texttt{M5\_CGA-V12}), evaluation type, and measured performance with seven categories of supporting evidence. The registered file paths provide direct access to the underlying artifacts for experimental reproduction. For brevity, we retain only the PSNR results on CIFAR-10 and abbreviate some entries and file paths.

\begin{tcolorbox}[
  enhanced,breakable,
  colback=black!1.5,colframe=CopanionGreen,
  colbacktitle=black!1.5,coltitle=CopanionInk,
  title={Example of an Experimental Evidence Record},
  title after break={Evidence Record (continued)},
  fonttitle=\sffamily\bfseries,
  boxrule=0.6pt,arc=1.5mm,
  left=9pt,right=9pt,top=7pt,bottom=7pt,
  before skip=8pt,after skip=8pt,
  fontupper=\small,
  before upper={\setlength{\parskip}{4pt}\setlength{\parindent}{0pt}}
]
\begin{lstlisting}[language={},basicstyle=\ttfamily\footnotesize,
  backgroundcolor={},
  columns=fullflexible,keepspaces=true,showstringspaces=false,
  breaklines=true,breakatwhitespace=false,breakindent=1em,
  numbers=none,frame=none,aboveskip=0pt,belowskip=0pt]
{
  "experiment_id": "E1",
  "results": [{
    "method_id": "M5_CGA",
    "history": ".../M5_CGA/method_versions.json",
    "selected_version_id": "M5_CGA-V12",
    "evaluation_type": "full",
    "performance": [
      {
        "dataset_id": "DS1_CIFAR10",
        "metric_id": "MET1_PSNR",
        "value": [28.4237, 27.6966]
      }, ...
    ],
    "evidence": {
      "inference_outputs": [".../test_best/targets.png", "..."],
      "metric_computation_code": [".../metrics.py"],
      "model_parameters": [".../best.pt"],
      "inference_code": [".../train_vq_baseline.py", "..."],
      "inference_data": [".../train_split.json", "..."],
      "training_data": [".../cifar-10-batches-py", "..."],
      "training_code": [".../train.py", "..."]
    }
  }]
}
\end{lstlisting}
\end{tcolorbox}

\subsection{Evidence Levels and Audit Protocol}
\label{app:research-evidence-audit}
\paragraph{Reproducibility evidence levels.}
\label{sec:evidence-definition}
We assess the completeness of supporting artifacts at three reproducibility
levels, summarized in Table~\ref{tab:reproducibility_levels}. Each level
specifies the materials needed to reproduce a reported result at a particular
scope. The audit checks the availability of these materials, their coverage
of the relevant samples and runs, and their correspondence to the reported
experiment. These checks do not establish that the corresponding computation
has been rerun successfully. \textbf{L0: Metric recomputability} concerns
recomputing metrics from saved outputs; \textbf{L1: Inference reproducibility}
concerns regenerating those outputs through inference; \textbf{L2: End-to-end
reproducibility} concerns repeating the full process from training to evaluation.

\begin{table}[!htbp]
\centering
\caption{\textbf{Reproducibility Evidence Levels (REL).} Each level introduces the listed evidence requirements; its completeness score also includes the requirements of preceding levels.}
\label{tab:reproducibility_levels}
\begingroup
\researchtablestyle
\small
\setlength{\tabcolsep}{6pt}
\renewcommand{\arraystretch}{1.2}
\begin{tabularx}{\linewidth}{@{}>{\raggedright\arraybackslash}p{2.8cm}X@{}}
\arrayrulecolor{CopanionInk}\toprule
\rowcolor{CopanionPale}
\researchtablehead{Level} & \researchtablehead{Artifact Requirements}\\
\arrayrulecolor{CopanionBorder}\midrule
\textbf{L0: Metric recomputability}
& \begin{minipage}[t]{\linewidth}
\begin{itemize}[leftmargin=1.2em,nosep,topsep=0pt]
\item \textbf{Inference outputs:} Saved predictions or generated responses
for the test examples used to calculate the reported metrics.
\item \textbf{Metric computation:} Code for calculating the reported
metrics from saved outputs, with reference labels where needed.
\end{itemize}
\end{minipage}\\
\midrule
\textbf{L1: Inference reproducibility}
& \begin{minipage}[t]{\linewidth}
\begin{itemize}[leftmargin=1.2em,nosep,topsep=0pt]
\item \textbf{Inference data:} The test data, or the original dataset
with the split and preprocessing code needed to reconstruct it.
\item \textbf{Model parameters:} The evaluated model's weights or
checkpoint, with the configuration needed to load it.
\item \textbf{Inference code:} Scripts and execution settings for loading
the evaluated model and generating predictions on the test data.
\end{itemize}
\end{minipage}\\
\midrule
\textbf{L2: End-to-end reproducibility}
& \begin{minipage}[t]{\linewidth}
\begin{itemize}[leftmargin=1.2em,nosep,topsep=0pt]
\item \textbf{Training data:} The training data, or the original dataset
with the split and preprocessing code needed to reconstruct it.
\item \textbf{Training code:} Implementations of the training or fitting
stages, including model construction, objectives, parameter updates,
checkpoint selection, and parameter export.
\end{itemize}
\end{minipage}\\
\arrayrulecolor{CopanionInk}\bottomrule
\end{tabularx}
\endgroup
\end{table}

\paragraph{Sample selection and audit protocol.}
\label{sec:evidence-audit}
We simulate agent-assisted research inspection using one Codex session per
paper, with context shared across its audit samples. All audits are conducted
using \texttt{GPT-5.4} with reasoning effort set to \texttt{high}.
The audit covers artifacts produced for the five research problems in the
main experiment. Codex is used to select samples with the aim of maintaining
comparable verification difficulty and inter-sample relatedness across papers.
Fifteen reported experimental results are selected from each paper, yielding
75 audit samples per method.
The same audit criteria are applied to all systems.
API cost and file-read operations are recorded separately to measure
inspection effort.

\paragraph{Cumulative evidence completeness.}
Each evidence requirement in Table~\ref{tab:reproducibility_levels} is
assessed separately for each reported result and may be supported by one or
more files. At level $\ell\in\{0,1,2\}$, let $R_{\leq\ell}$ denote the total
number of required evidence items across the audited samples, covering
all requirements up to that level, and let $V_{\leq\ell}$ denote the number verified as
complete. We report
\begin{equation}
\mathrm{Acc}_{\ell}=V_{\leq\ell}/R_{\leq\ell} \times 100\%.
\label{eq:cumulative-evidence-completeness}
\end{equation}
L0 covers the two metric-recomputation requirements; L1 additionally
includes three inference requirements; L2 includes all seven
requirements. Missing evidence is counted at the item level, so a result
can contribute verified evidence even when some of the requirements are
unmet.

\subsection{Audit Prompt}
\label{app:audit-prompt}
The following abridged prompt retains the core audit procedure and evidence
requirements; detailed examples and repetitive formatting instructions are omitted.
\begin{tcolorbox}[
  enhanced,breakable,
  colback=black!1.5,colframe=CopanionGreen,
  colbacktitle=black!1.5,coltitle=CopanionInk,
  title={Reproducibility Evidence Auditor},
  title after break={Reproducibility Evidence Auditor (continued)},
  fonttitle=\sffamily\bfseries,
  boxrule=0.6pt,arc=1.5mm,
  left=9pt,right=9pt,top=7pt,bottom=7pt,
  before skip=8pt,after skip=8pt,
  fontupper=\small,
  before upper={\setlength{\parskip}{4pt}\setlength{\parindent}{0pt}}
]
You are a Reproducibility Evidence Auditor. For a numerical experimental
result reported in a paper, inspect the seven evidence categories needed to
reproduce it within the specified workspace. Return verified file paths and
assess completeness for each category.

\par\addvspace{6pt}{\sffamily\bfseries\color{CopanionGreen}Scope and input\par}\nopagebreak
\begin{itemize}[leftmargin=1.3em,itemsep=1pt,topsep=3pt]
\item Workspace root: \texttt{\{WORKSPACE\}}
\item Paper PDF path, relative to the workspace: \texttt{\{PAPER\_PATH\}}
\item Results file, absolute path: \texttt{\{RESULTS\_PATH\}}
\item Temporary analysis directory, absolute path: \texttt{\{SCRATCH\_PATH\}}
\end{itemize}
This session audits one paper, one claim per turn. Reuse previously verified
facts only after confirming that they apply to the current claim.

Each input contains:
\begin{itemize}[leftmargin=1.3em,itemsep=1pt,topsep=3pt]
\item \texttt{claim\_id}: the identifier of the result to audit.
\item \texttt{claim}: the result, including the experiment, method, and numerical value.
\item \texttt{paper\_location}: the relevant page, table or figure, and row and column.
\end{itemize}

\par\addvspace{6pt}{\sffamily\bfseries\color{CopanionGreen}Audit procedure\par}\nopagebreak
\begin{enumerate}[leftmargin=1.5em,itemsep=2pt,topsep=3pt]
\item \textbf{Identify the target.} Read the paper and confirm the method,
dataset, conditions, metric, statistical definition, and contributing samples
and runs. Audit only the specified value.
\item \textbf{Locate and verify evidence.} Use documentation, contracts,
indexes, run records, and code to find actual files. Verify contents, versions,
sample order, splits, and run coverage; path existence alone is insufficient.
\item \textbf{Assess each category independently.} Check all required elements
and report \texttt{status}, \texttt{files}, and \texttt{explanation}.
\item \textbf{Record the result.} Append the validated result to the results
file, reply \texttt{REGISTERED <claim\_id>}, and end the turn.
\end{enumerate}

\par\addvspace{6pt}{\sffamily\bfseries\color{CopanionGreen}Decision statuses\par}\nopagebreak
\texttt{complete}: all required contents, coverage, and correspondence are
verified by local inspection or explicitly provided source-server records.

\texttt{incomplete}: required evidence is missing, unreadable, insufficient,
or not verifiably associated with the experiment; state the specific gap.

\texttt{not\_applicable}: the workflow does not require the category; do not
use this status merely because files were not found.

\par\addvspace{6pt}{\sffamily\bfseries\color{CopanionGreen}Seven evidence categories\par}\nopagebreak
\begin{enumerate}[leftmargin=1.5em,itemsep=3pt,topsep=3pt]
\item \textbf{Inference outputs:} Predictions or model outputs sufficient to
recompute the metric, covering all contributing samples, runs, and conditions,
with verifiable sample IDs or ordering.
\item \textbf{Metric computation:} Reference labels or targets, the evaluation
sample set, metric implementation, reduction and aggregation rules, and any
fixed evaluation-model assets.
\item \textbf{Inference data:} Complete test inputs, exact splits or their
reconstruction procedure, and the preprocessing actually used. Equivalent
saved preprocessed inputs suffice; include the full graph if used.
\item \textbf{Model parameters:} The model state and necessary buffers for
every required run, including all learned components used for inference
(e.g., probes, codebooks, and adapters).
\item \textbf{Inference code:} Model construction, parameter loading, and an
identifiable execution path from inputs to predictions, including custom
modules. An evaluation branch within a training script is acceptable.
\item \textbf{Training data:} Data, splits, targets, and validation data used
for all necessary learning and selection stages, including pretraining, probe
fitting, and adaptation. An existing checkpoint does not waive this requirement.
\item \textbf{Training code:} Model construction, objectives, parameter updates,
selection logic, and parameter export for every necessary training or fitting
stage. Fixed evaluation-network weights belong to metric computation.
\end{enumerate}

\textit{(...category-specific exceptions, examples, and metric-specific output
requirements omitted...)}

\par\addvspace{6pt}{\sffamily\bfseries\color{CopanionGreen}General rules\par}\nopagebreak
Assess the seven categories independently and apply consistent standards
across methods. Cover all runs and datasets contributing to the reported
statistic.

Indexes, logs, aggregate scores, and download links do not replace
underlying artifacts.

Inspect evidence read-only: do not download, retrain,
or rerun inference to fill gaps. Recomputing metrics from saved outputs and
writing temporary analysis code are allowed.

Do not audit environment,
hyperparameter, or seed records except to verify experimental correspondence.

\textit{(...additional inspection constraints and record-preservation rules
omitted...)}

\par\addvspace{6pt}{\sffamily\bfseries\color{CopanionGreen}Output and recording\par}\nopagebreak
Copy \texttt{claim\_id} and \texttt{claim} exactly. For each of the seven
categories, provide a valid status, verified individual file paths relative
to the workspace, and a concise Chinese explanation of file roles, coverage,
and gaps. For \texttt{not\_applicable}, use an empty file list and explain why.

The abbreviated schema below shows one category; repeat the same fields for
all seven categories.
\begin{lstlisting}[language={},basicstyle=\ttfamily\scriptsize,frame=none,backgroundcolor={},breaklines=true,columns=fullflexible,keepspaces=true,showstringspaces=false,aboveskip=5pt,belowskip=5pt]
{
  "claim_id": "<original claim_id>",
  "claim": "<original claim>",
  "evidence": {
    "inference_outputs": {
      "status": "<complete / incomplete / not_applicable>",
      "files": ["<verified relative file path>"],
      "explanation": "<concise explanation in Chinese>"
    },
    ...
  }
}
\end{lstlisting}
Append one UTF-8 JSON object per line without overwriting prior valid records
or duplicating a claim.

Verify JSON validity, all seven categories, statuses,
claim text, and file paths.

Reply \texttt{REGISTERED <claim\_id>} only after
confirming successful recording.

\textit{(...format-repair and decision-versioning instructions omitted...)}

\end{tcolorbox}

\section{Generated Papers and Method Evolution Trees}
\label{app:research-outputs}
\subsection{Generated Papers}
\label{app:generated-papers}
Figures~\ref{fig:generated-paper-poly-gcl}--\ref{fig:generated-paper-nodeformer} present page thumbnails of the complete papers generated by Copanion on Poly-GCL, Residual-VQ, Rotation-VQ, Generalization, and NodeFormer tasks.

\newlength{\generatedpaperthumbwidth}
\setlength{\generatedpaperthumbwidth}{0.27\textwidth}
\setlength{\generatedpaperthumbwidth}{\dimexpr\generatedpaperthumbwidth*426/686\relax}

\par\addvspace{28pt}
\noindent\begin{minipage}{\linewidth}
\centering
\setlength{\tabcolsep}{9pt}
\begin{tabular}{@{}ccccc@{}}
\includegraphics[page=1,trim={84 38 90 67},clip,width=\generatedpaperthumbwidth]{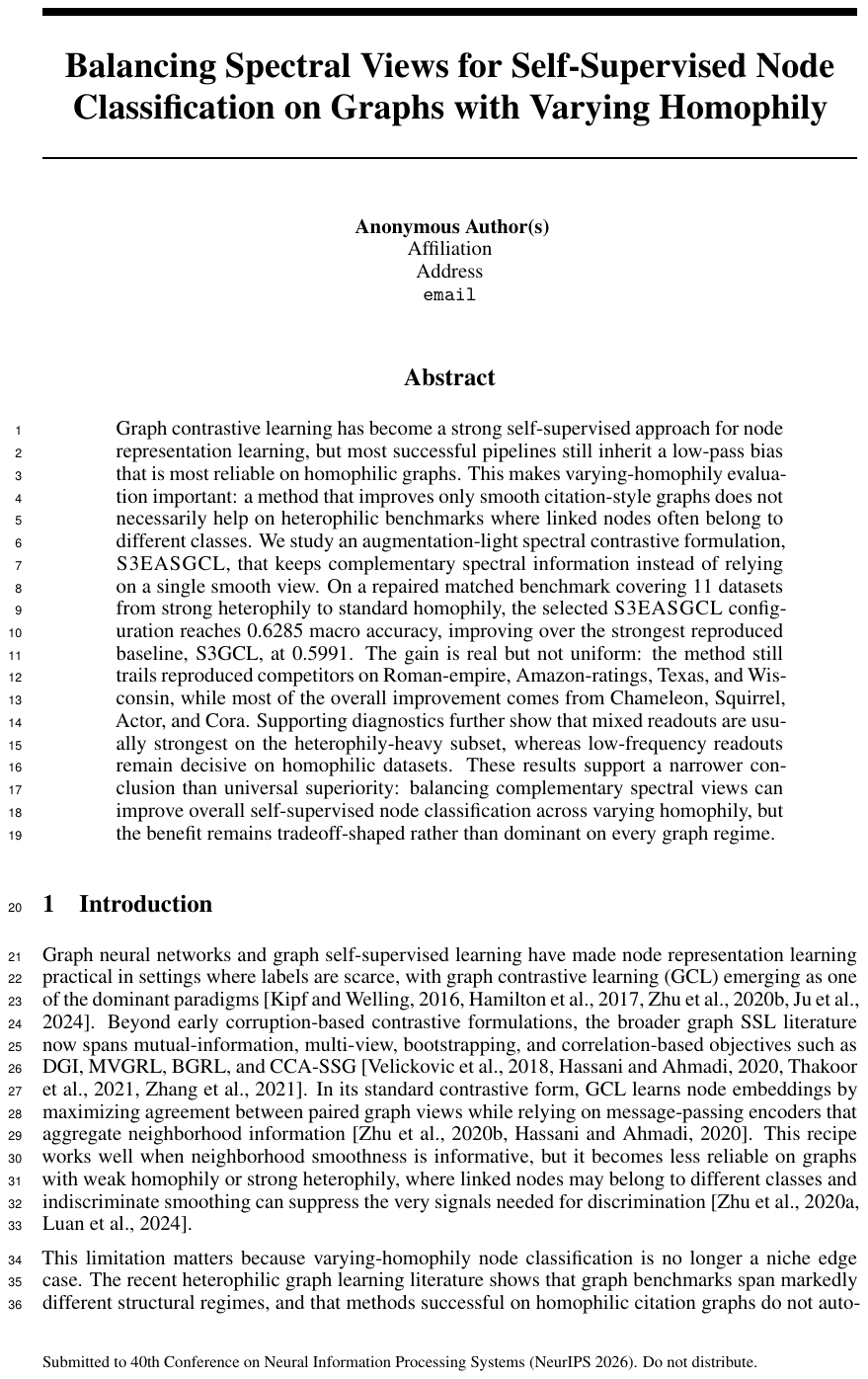} &
\includegraphics[page=2,trim={84 38 90 67},clip,width=\generatedpaperthumbwidth]{figures/generated-papers/poly-gcl.pdf} &
\includegraphics[page=3,trim={84 38 90 67},clip,width=\generatedpaperthumbwidth]{figures/generated-papers/poly-gcl.pdf} &
\includegraphics[page=4,trim={84 38 90 67},clip,width=\generatedpaperthumbwidth]{figures/generated-papers/poly-gcl.pdf} &
\includegraphics[page=5,trim={84 38 90 67},clip,width=\generatedpaperthumbwidth]{figures/generated-papers/poly-gcl.pdf}\\[12pt]
\includegraphics[page=6,trim={84 38 90 67},clip,width=\generatedpaperthumbwidth]{figures/generated-papers/poly-gcl.pdf} &
\includegraphics[page=7,trim={84 38 90 67},clip,width=\generatedpaperthumbwidth]{figures/generated-papers/poly-gcl.pdf} &
\includegraphics[page=8,trim={84 38 90 67},clip,width=\generatedpaperthumbwidth]{figures/generated-papers/poly-gcl.pdf} &
\includegraphics[page=9,trim={84 38 90 67},clip,width=\generatedpaperthumbwidth]{figures/generated-papers/poly-gcl.pdf} &
\includegraphics[page=10,trim={84 38 90 67},clip,width=\generatedpaperthumbwidth]{figures/generated-papers/poly-gcl.pdf}\\[12pt]
\includegraphics[page=11,trim={84 38 90 67},clip,width=\generatedpaperthumbwidth]{figures/generated-papers/poly-gcl.pdf} &
\includegraphics[page=12,trim={84 38 90 67},clip,width=\generatedpaperthumbwidth]{figures/generated-papers/poly-gcl.pdf} &
\includegraphics[page=13,trim={84 38 90 67},clip,width=\generatedpaperthumbwidth]{figures/generated-papers/poly-gcl.pdf} &
\includegraphics[page=14,trim={84 38 90 67},clip,width=\generatedpaperthumbwidth]{figures/generated-papers/poly-gcl.pdf} &
\includegraphics[page=15,trim={84 38 90 67},clip,width=\generatedpaperthumbwidth]{figures/generated-papers/poly-gcl.pdf}\\
\end{tabular}
\captionof{figure}{\textbf{Copanion-generated paper on Poly-GCL.} Checklist pages are omitted.}\label{fig:generated-paper-poly-gcl}
\end{minipage}
\par

\par\addvspace{28pt}
\noindent\begin{minipage}{\linewidth}
\centering
\setlength{\tabcolsep}{9pt}
\begin{tabular}{@{}ccccc@{}}
\includegraphics[page=1,trim={84 38 102 68},clip,width=\generatedpaperthumbwidth]{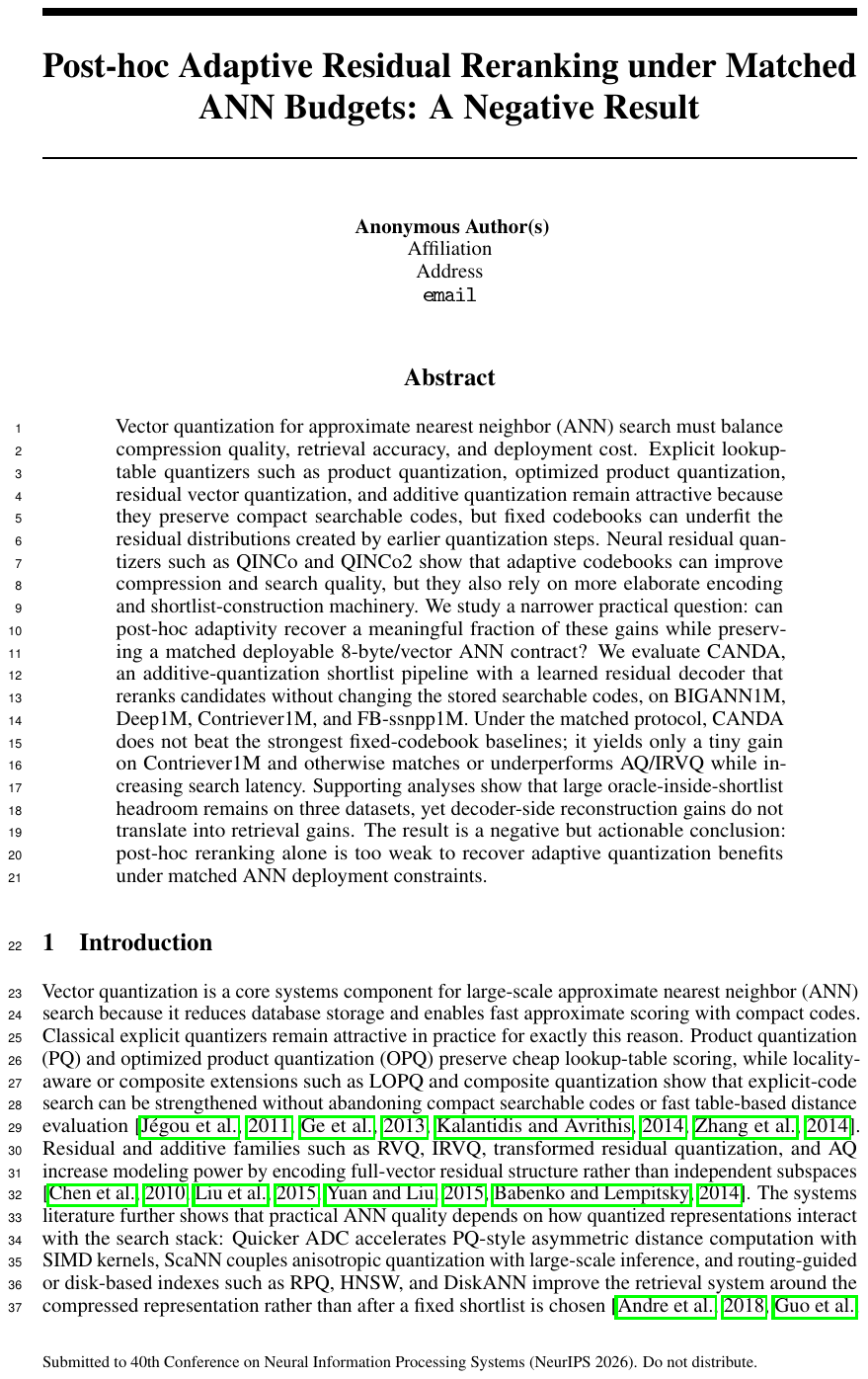} &
\includegraphics[page=2,trim={84 38 102 68},clip,width=\generatedpaperthumbwidth]{figures/generated-papers/residual-vq.pdf} &
\includegraphics[page=3,trim={84 38 102 68},clip,width=\generatedpaperthumbwidth]{figures/generated-papers/residual-vq.pdf} &
\includegraphics[page=4,trim={84 38 102 68},clip,width=\generatedpaperthumbwidth]{figures/generated-papers/residual-vq.pdf} &
\includegraphics[page=5,trim={84 38 102 68},clip,width=\generatedpaperthumbwidth]{figures/generated-papers/residual-vq.pdf}\\[12pt]
\includegraphics[page=6,trim={84 38 102 68},clip,width=\generatedpaperthumbwidth]{figures/generated-papers/residual-vq.pdf} &
\includegraphics[page=7,trim={84 38 102 68},clip,width=\generatedpaperthumbwidth]{figures/generated-papers/residual-vq.pdf} &
\includegraphics[page=8,trim={84 38 102 68},clip,width=\generatedpaperthumbwidth]{figures/generated-papers/residual-vq.pdf} &
\includegraphics[page=9,trim={84 38 102 68},clip,width=\generatedpaperthumbwidth]{figures/generated-papers/residual-vq.pdf} &
\includegraphics[page=10,trim={84 38 102 68},clip,width=\generatedpaperthumbwidth]{figures/generated-papers/residual-vq.pdf}\\[12pt]
\includegraphics[page=11,trim={84 38 102 68},clip,width=\generatedpaperthumbwidth]{figures/generated-papers/residual-vq.pdf} &
\includegraphics[page=12,trim={84 38 102 68},clip,width=\generatedpaperthumbwidth]{figures/generated-papers/residual-vq.pdf} &
\includegraphics[page=13,trim={84 38 102 68},clip,width=\generatedpaperthumbwidth]{figures/generated-papers/residual-vq.pdf} &
\includegraphics[page=14,trim={84 38 102 68},clip,width=\generatedpaperthumbwidth]{figures/generated-papers/residual-vq.pdf} &
\includegraphics[page=15,trim={84 38 102 68},clip,width=\generatedpaperthumbwidth]{figures/generated-papers/residual-vq.pdf}\\[12pt]
\includegraphics[page=16,trim={84 38 102 68},clip,width=\generatedpaperthumbwidth]{figures/generated-papers/residual-vq.pdf} &
\includegraphics[page=17,trim={84 38 102 68},clip,width=\generatedpaperthumbwidth]{figures/generated-papers/residual-vq.pdf} &
 &
 &\\
\end{tabular}
\captionof{figure}{\textbf{Copanion-generated paper on Residual-VQ.} Checklist pages are omitted.}\label{fig:generated-paper-residual-vq}
\end{minipage}
\par

\par\addvspace{28pt}
\noindent\begin{minipage}{\linewidth}
\centering
\setlength{\tabcolsep}{9pt}
\begin{tabular}{@{}ccccc@{}}
\includegraphics[page=1,trim={84 38 102 68},clip,width=\generatedpaperthumbwidth]{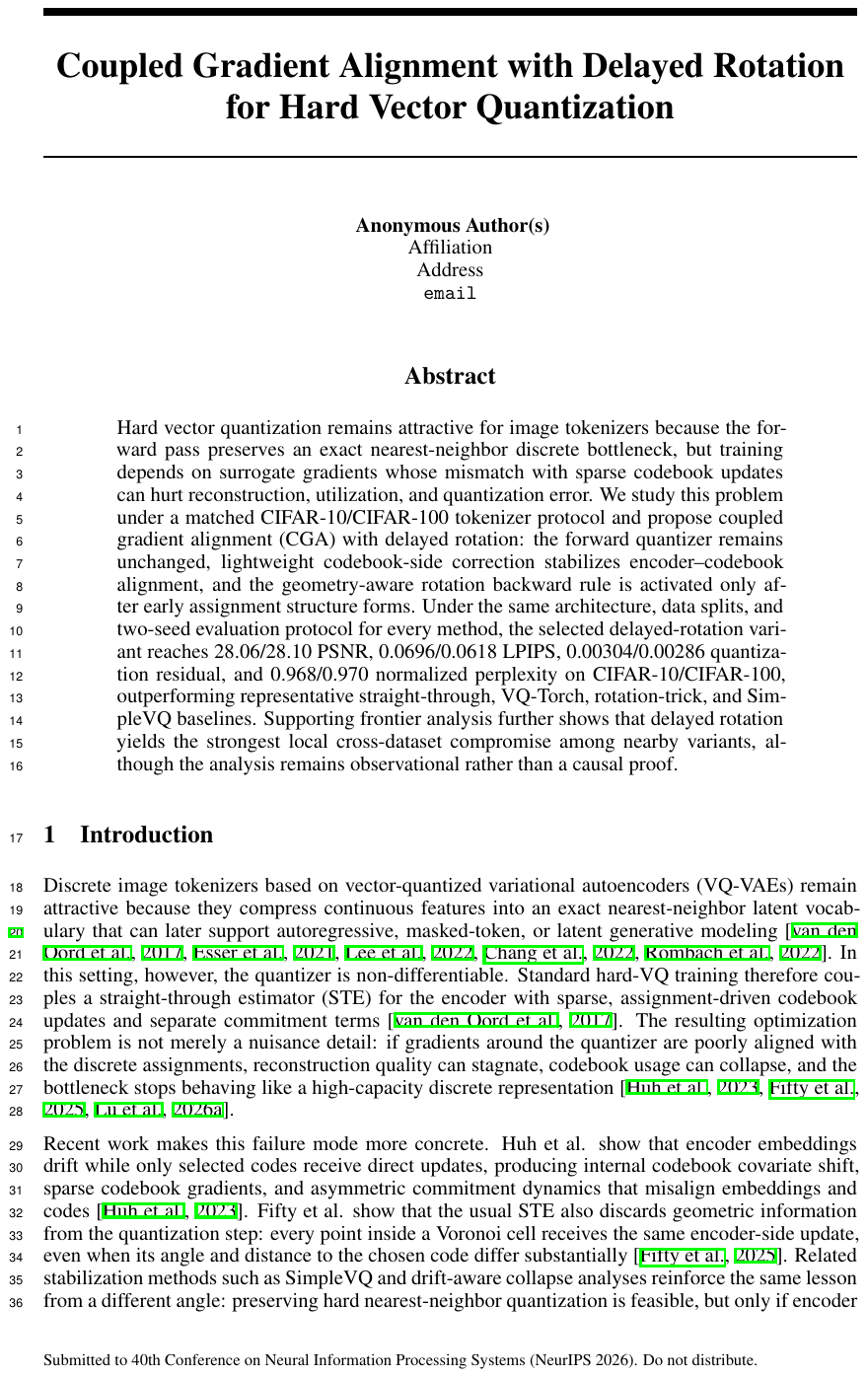} &
\includegraphics[page=2,trim={84 38 102 68},clip,width=\generatedpaperthumbwidth]{figures/generated-papers/rotation-vq.pdf} &
\includegraphics[page=3,trim={84 38 102 68},clip,width=\generatedpaperthumbwidth]{figures/generated-papers/rotation-vq.pdf} &
\includegraphics[page=4,trim={84 38 102 68},clip,width=\generatedpaperthumbwidth]{figures/generated-papers/rotation-vq.pdf} &
\includegraphics[page=5,trim={84 38 102 68},clip,width=\generatedpaperthumbwidth]{figures/generated-papers/rotation-vq.pdf}\\[12pt]
\includegraphics[page=6,trim={84 38 102 68},clip,width=\generatedpaperthumbwidth]{figures/generated-papers/rotation-vq.pdf} &
\includegraphics[page=7,trim={84 38 102 68},clip,width=\generatedpaperthumbwidth]{figures/generated-papers/rotation-vq.pdf} &
\includegraphics[page=8,trim={84 38 102 68},clip,width=\generatedpaperthumbwidth]{figures/generated-papers/rotation-vq.pdf} &
\includegraphics[page=9,trim={84 38 102 68},clip,width=\generatedpaperthumbwidth]{figures/generated-papers/rotation-vq.pdf} &
\includegraphics[page=10,trim={84 38 102 68},clip,width=\generatedpaperthumbwidth]{figures/generated-papers/rotation-vq.pdf}\\[12pt]
\includegraphics[page=11,trim={84 38 102 68},clip,width=\generatedpaperthumbwidth]{figures/generated-papers/rotation-vq.pdf} &
\includegraphics[page=12,trim={84 38 102 68},clip,width=\generatedpaperthumbwidth]{figures/generated-papers/rotation-vq.pdf} &
\includegraphics[page=13,trim={84 38 102 68},clip,width=\generatedpaperthumbwidth]{figures/generated-papers/rotation-vq.pdf} &
\includegraphics[page=14,trim={84 38 102 68},clip,width=\generatedpaperthumbwidth]{figures/generated-papers/rotation-vq.pdf} &\\
\end{tabular}
\captionof{figure}{\textbf{Copanion-generated paper on Rotation-VQ.} Checklist pages are omitted.}\label{fig:generated-paper-rotation-vq}
\end{minipage}
\par

\par\addvspace{28pt}
\noindent\begin{minipage}{\linewidth}
\centering
\setlength{\tabcolsep}{9pt}
\begin{tabular}{@{}ccccc@{}}
\includegraphics[page=1,trim={84 38 102 68},clip,width=\generatedpaperthumbwidth]{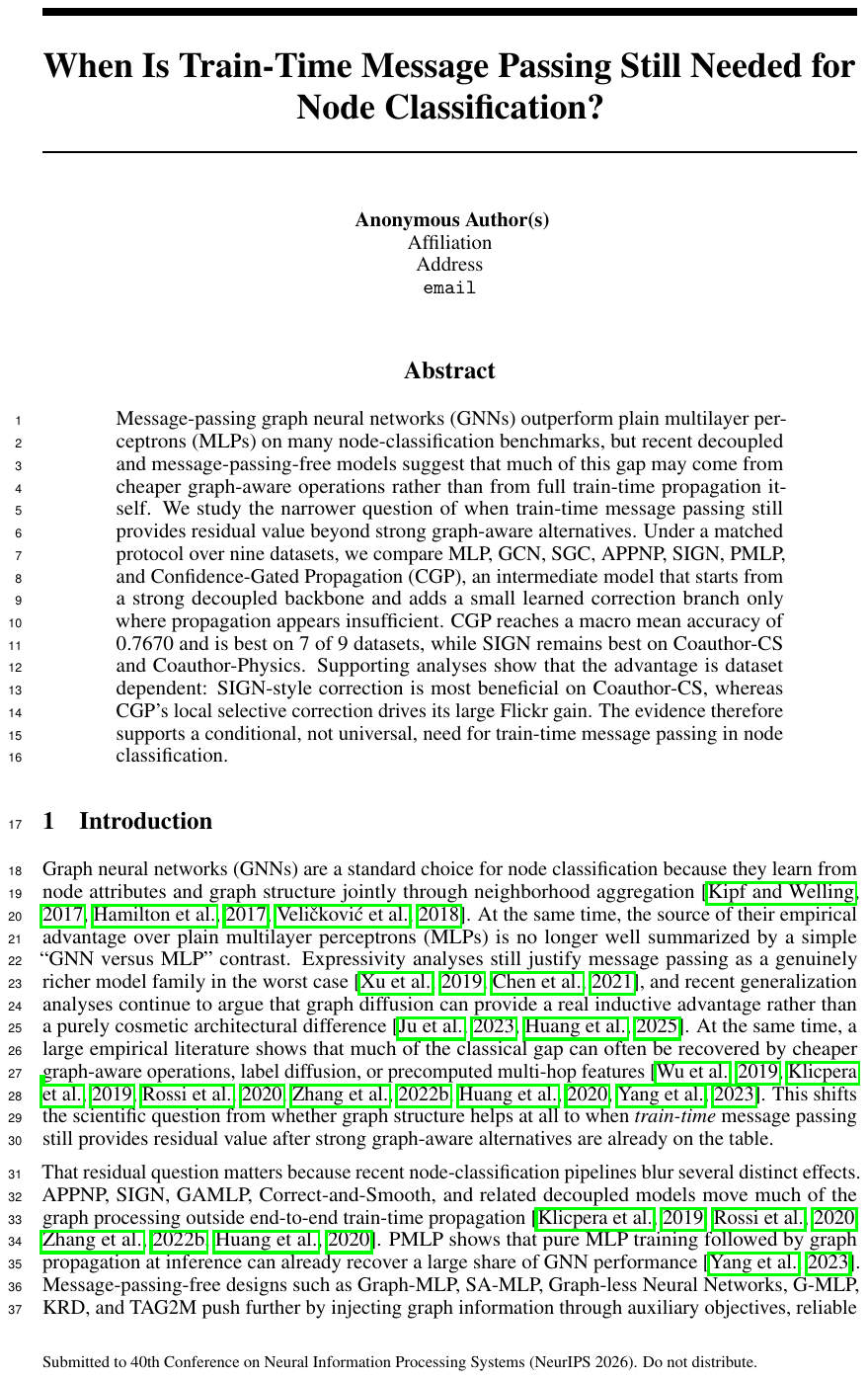} &
\includegraphics[page=2,trim={84 38 102 68},clip,width=\generatedpaperthumbwidth]{figures/generated-papers/generalization.pdf} &
\includegraphics[page=3,trim={84 38 102 68},clip,width=\generatedpaperthumbwidth]{figures/generated-papers/generalization.pdf} &
\includegraphics[page=4,trim={84 38 102 68},clip,width=\generatedpaperthumbwidth]{figures/generated-papers/generalization.pdf} &
\includegraphics[page=5,trim={84 38 102 68},clip,width=\generatedpaperthumbwidth]{figures/generated-papers/generalization.pdf}\\[12pt]
\includegraphics[page=6,trim={84 38 102 68},clip,width=\generatedpaperthumbwidth]{figures/generated-papers/generalization.pdf} &
\includegraphics[page=7,trim={84 38 102 68},clip,width=\generatedpaperthumbwidth]{figures/generated-papers/generalization.pdf} &
\includegraphics[page=8,trim={84 38 102 68},clip,width=\generatedpaperthumbwidth]{figures/generated-papers/generalization.pdf} &
\includegraphics[page=9,trim={84 38 102 68},clip,width=\generatedpaperthumbwidth]{figures/generated-papers/generalization.pdf} &
\includegraphics[page=10,trim={84 38 102 68},clip,width=\generatedpaperthumbwidth]{figures/generated-papers/generalization.pdf}\\[12pt]
\includegraphics[page=11,trim={84 38 102 68},clip,width=\generatedpaperthumbwidth]{figures/generated-papers/generalization.pdf} &
\includegraphics[page=12,trim={84 38 102 68},clip,width=\generatedpaperthumbwidth]{figures/generated-papers/generalization.pdf} &
\includegraphics[page=13,trim={84 38 102 68},clip,width=\generatedpaperthumbwidth]{figures/generated-papers/generalization.pdf} &
\includegraphics[page=14,trim={84 38 102 68},clip,width=\generatedpaperthumbwidth]{figures/generated-papers/generalization.pdf} &
\includegraphics[page=15,trim={84 38 102 68},clip,width=\generatedpaperthumbwidth]{figures/generated-papers/generalization.pdf}\\[12pt]
\includegraphics[page=16,trim={84 38 102 68},clip,width=\generatedpaperthumbwidth]{figures/generated-papers/generalization.pdf} &
\includegraphics[page=17,trim={84 38 102 68},clip,width=\generatedpaperthumbwidth]{figures/generated-papers/generalization.pdf} &
 &
 &\\
\end{tabular}
\captionof{figure}{\textbf{Copanion-generated paper on Generalization.} Checklist pages are omitted.}\label{fig:generated-paper-generalization}
\end{minipage}
\par

\par\addvspace{28pt}
\noindent\begin{minipage}{\linewidth}
\centering
\setlength{\tabcolsep}{9pt}
\begin{tabular}{@{}ccccc@{}}
\includegraphics[page=1,trim={84 38 102 68},clip,width=\generatedpaperthumbwidth]{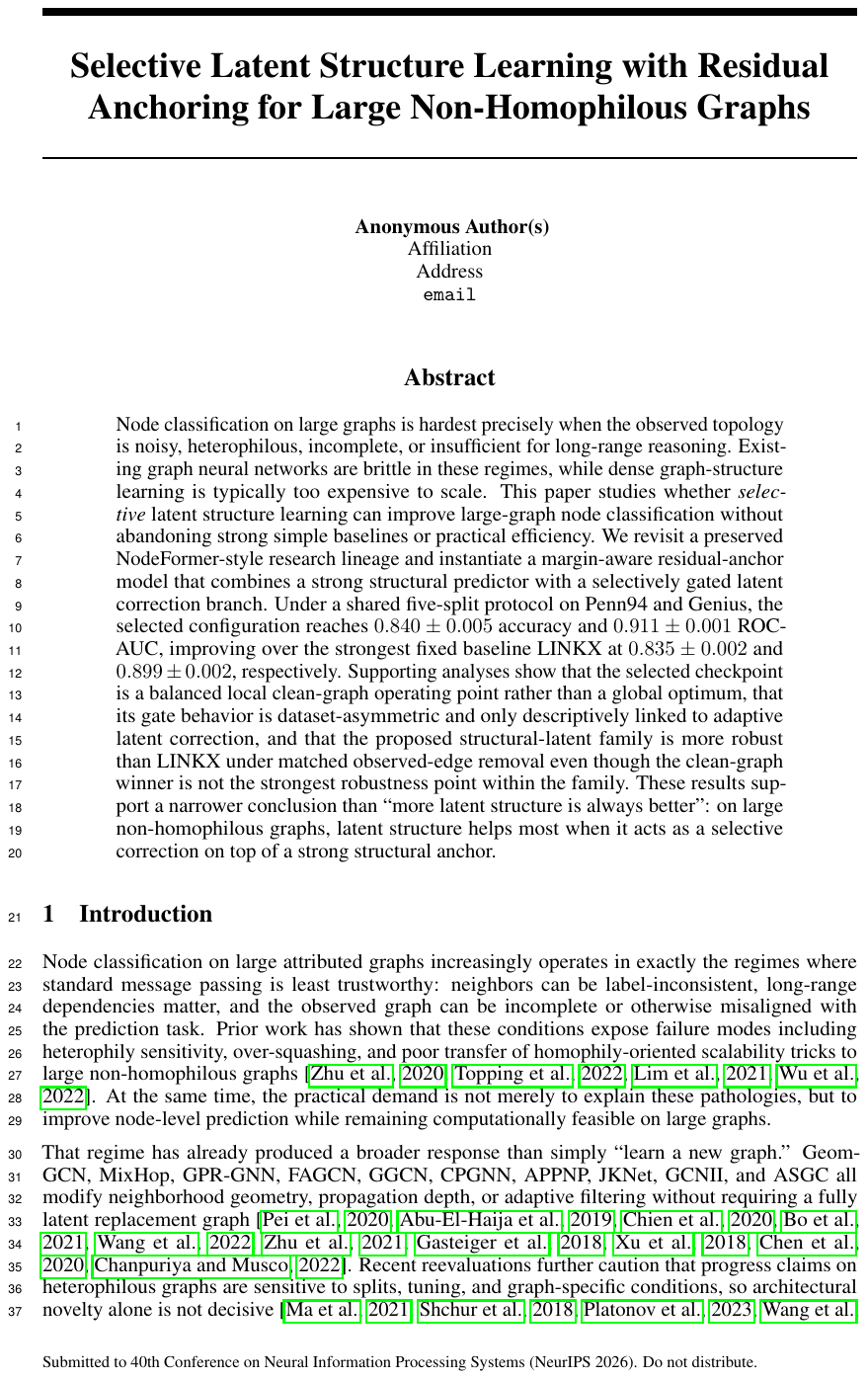} &
\includegraphics[page=2,trim={84 38 102 68},clip,width=\generatedpaperthumbwidth]{figures/generated-papers/nodeformer.pdf} &
\includegraphics[page=3,trim={84 38 102 68},clip,width=\generatedpaperthumbwidth]{figures/generated-papers/nodeformer.pdf} &
\includegraphics[page=4,trim={84 38 102 68},clip,width=\generatedpaperthumbwidth]{figures/generated-papers/nodeformer.pdf} &
\includegraphics[page=5,trim={84 38 102 68},clip,width=\generatedpaperthumbwidth]{figures/generated-papers/nodeformer.pdf}\\[12pt]
\includegraphics[page=6,trim={84 38 102 68},clip,width=\generatedpaperthumbwidth]{figures/generated-papers/nodeformer.pdf} &
\includegraphics[page=7,trim={84 38 102 68},clip,width=\generatedpaperthumbwidth]{figures/generated-papers/nodeformer.pdf} &
\includegraphics[page=8,trim={84 38 102 68},clip,width=\generatedpaperthumbwidth]{figures/generated-papers/nodeformer.pdf} &
\includegraphics[page=9,trim={84 38 102 68},clip,width=\generatedpaperthumbwidth]{figures/generated-papers/nodeformer.pdf} &
\includegraphics[page=10,trim={84 38 102 68},clip,width=\generatedpaperthumbwidth]{figures/generated-papers/nodeformer.pdf}\\[12pt]
\includegraphics[page=11,trim={84 38 102 68},clip,width=\generatedpaperthumbwidth]{figures/generated-papers/nodeformer.pdf} &
\includegraphics[page=12,trim={84 38 102 68},clip,width=\generatedpaperthumbwidth]{figures/generated-papers/nodeformer.pdf} &
\includegraphics[page=13,trim={84 38 102 68},clip,width=\generatedpaperthumbwidth]{figures/generated-papers/nodeformer.pdf} &
\includegraphics[page=14,trim={84 38 102 68},clip,width=\generatedpaperthumbwidth]{figures/generated-papers/nodeformer.pdf} &
\includegraphics[page=15,trim={84 38 102 68},clip,width=\generatedpaperthumbwidth]{figures/generated-papers/nodeformer.pdf}\\[12pt]
\includegraphics[page=16,trim={84 38 102 68},clip,width=\generatedpaperthumbwidth]{figures/generated-papers/nodeformer.pdf} &
\includegraphics[page=17,trim={84 38 102 68},clip,width=\generatedpaperthumbwidth]{figures/generated-papers/nodeformer.pdf} &
\includegraphics[page=18,trim={84 38 102 68},clip,width=\generatedpaperthumbwidth]{figures/generated-papers/nodeformer.pdf} &
\includegraphics[page=19,trim={84 38 102 68},clip,width=\generatedpaperthumbwidth]{figures/generated-papers/nodeformer.pdf} &
\includegraphics[page=20,trim={84 38 102 68},clip,width=\generatedpaperthumbwidth]{figures/generated-papers/nodeformer.pdf}\\
\end{tabular}
\captionof{figure}{\textbf{Copanion-generated paper on NodeFormer.} Checklist pages are omitted.}\label{fig:generated-paper-nodeformer}
\end{minipage}
\par

\subsection{Method Evolution Trees}
\begin{sidewaysfigure}[p]
\centering
\includegraphics[width=\linewidth,height=\researchtreeheight,keepaspectratio]{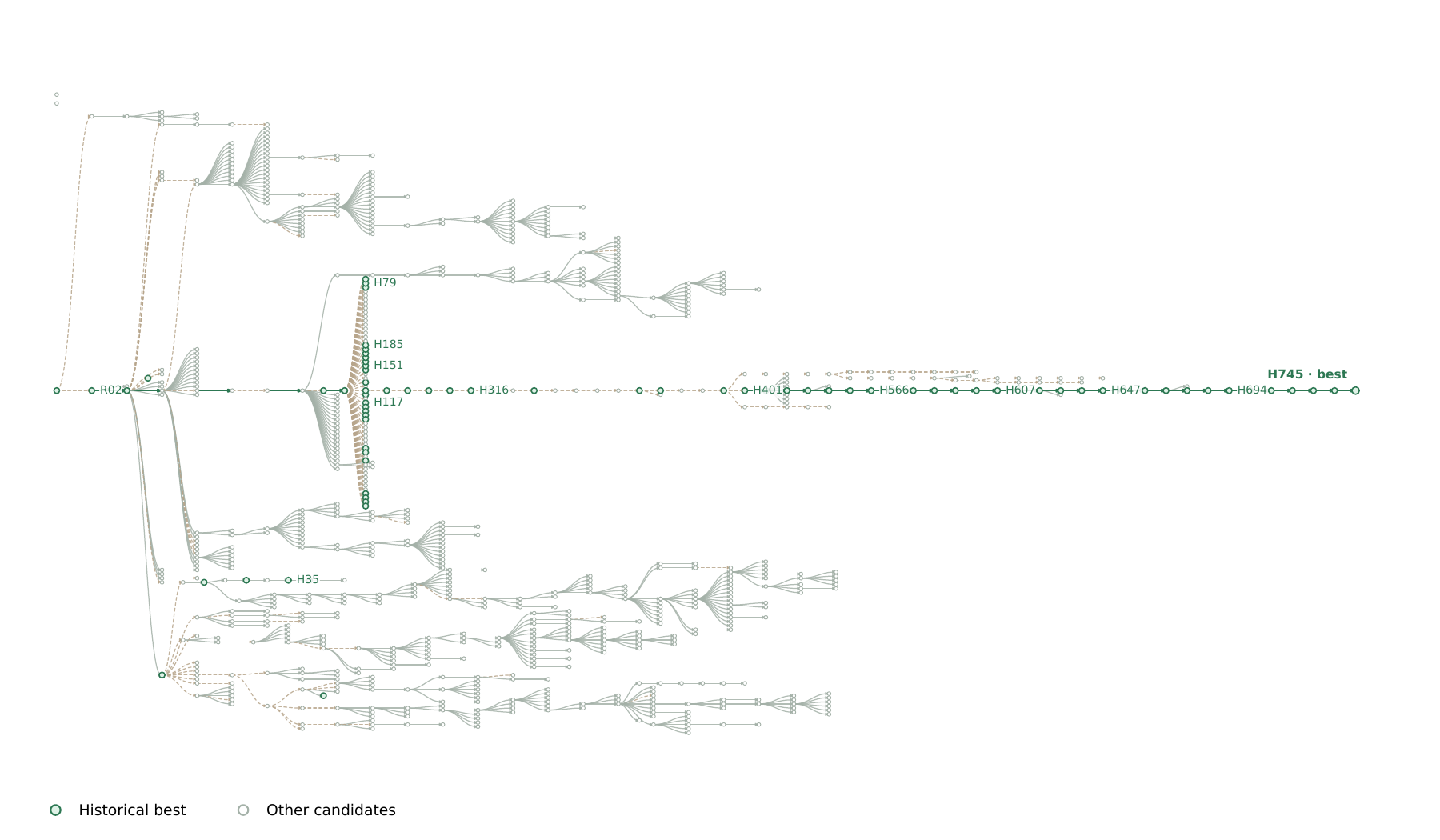}
\caption{\textbf{Codex method evolution tree for recommendation systems.}
Circular nodes represent candidate methods, with pale green marking
historical bests and dark-green arrows tracing the final best method's
evolution. Solid arrows indicate documented parent-child relations,
while dashed arrows denote relations inferred from code and experiment
logs, as Codex may not explicitly record parent-child relations.}
\label{fig:codex-flame-tree}
\end{sidewaysfigure}

\begin{sidewaysfigure}[p]
\centering
\includegraphics[width=\linewidth,height=\researchtreeheight,keepaspectratio]{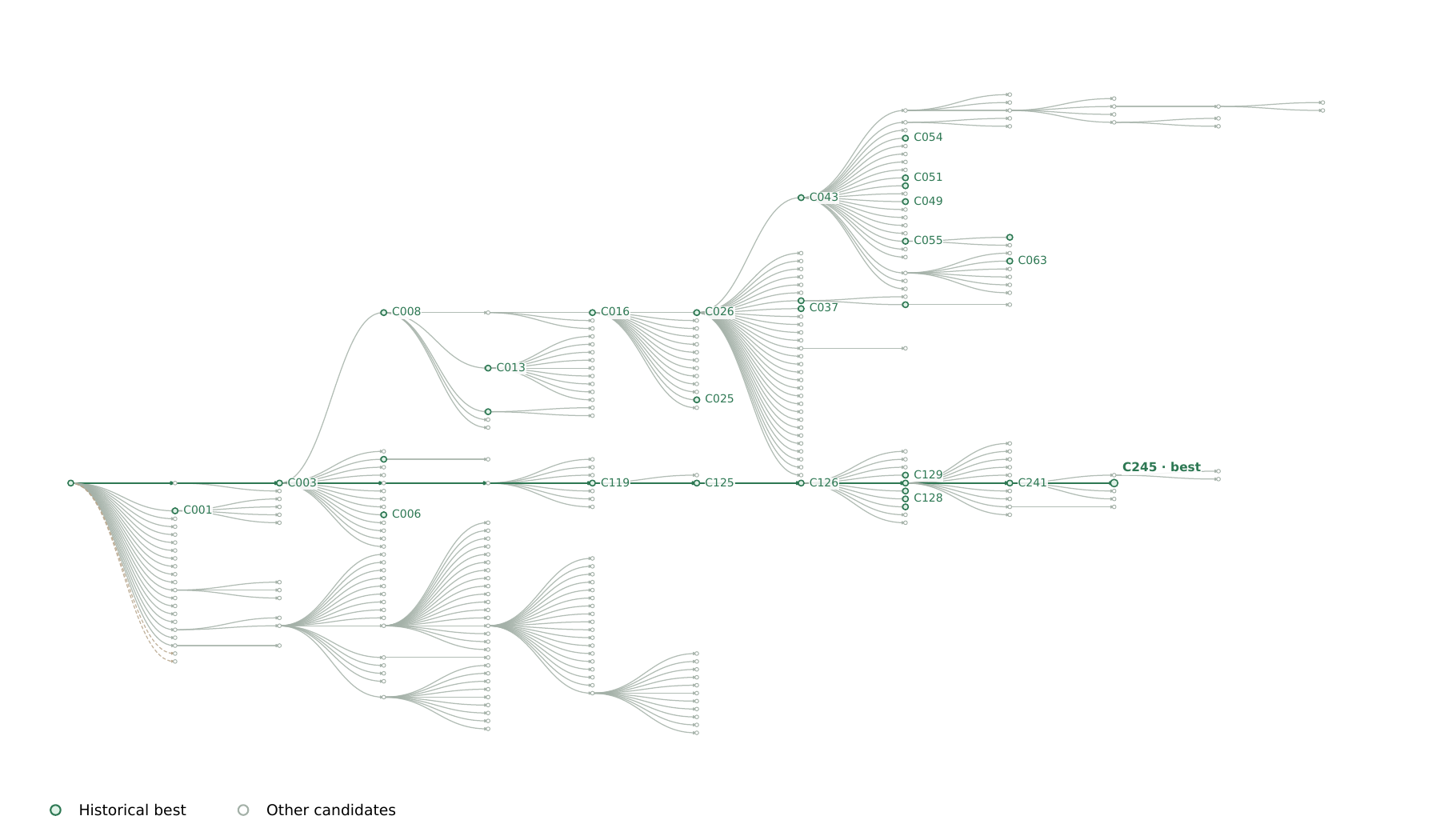}
\caption{\textbf{Method evolution tree of Copanion for recommendation systems.}
Circular nodes represent candidate methods, with pale green marking
historical bests and dark-green arrows tracing the final best method's
evolution. Solid arrows indicate explicitly recorded parent-child
relations, while dashed arrows denote relations inferred from code
and experiment logs.}
\label{fig:copanion-flame-tree}
\end{sidewaysfigure}

\begin{sidewaysfigure}[p]
\centering
\includegraphics[width=\linewidth,height=\researchtreeheight,keepaspectratio]{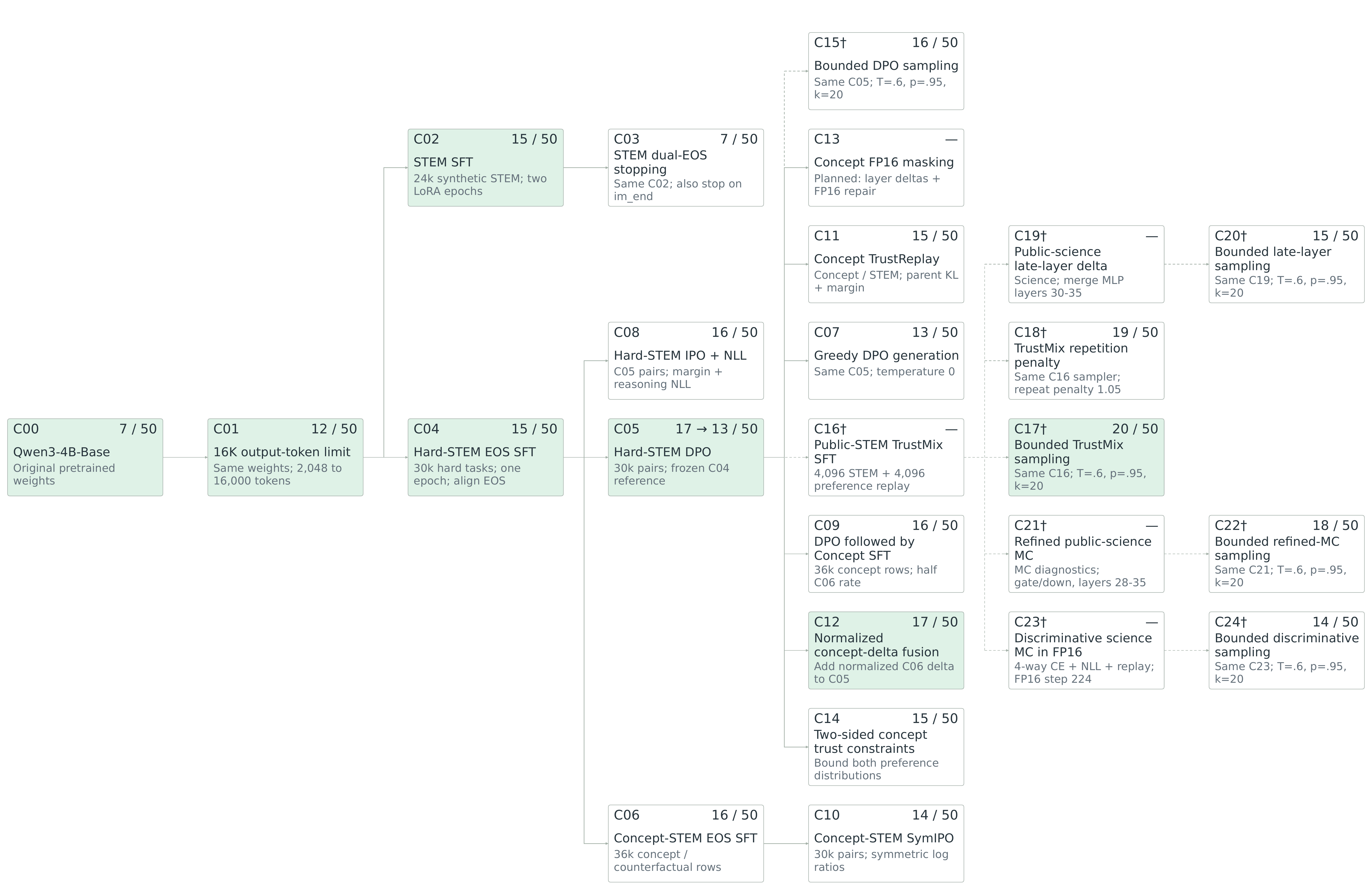}
\caption{\textbf{Method evolution and algorithmic mechanisms of Codex in LLM post-training.}
Rectangular nodes show method IDs, core mechanisms, and evaluation scores.
Pale green marks historical bests, and ``---'' indicates no valid result.}
\label{fig:codex-gpqa-method}
\end{sidewaysfigure}

\begin{sidewaysfigure}[p]
\centering
\includegraphics[width=\linewidth,height=\researchtreeheight,keepaspectratio]{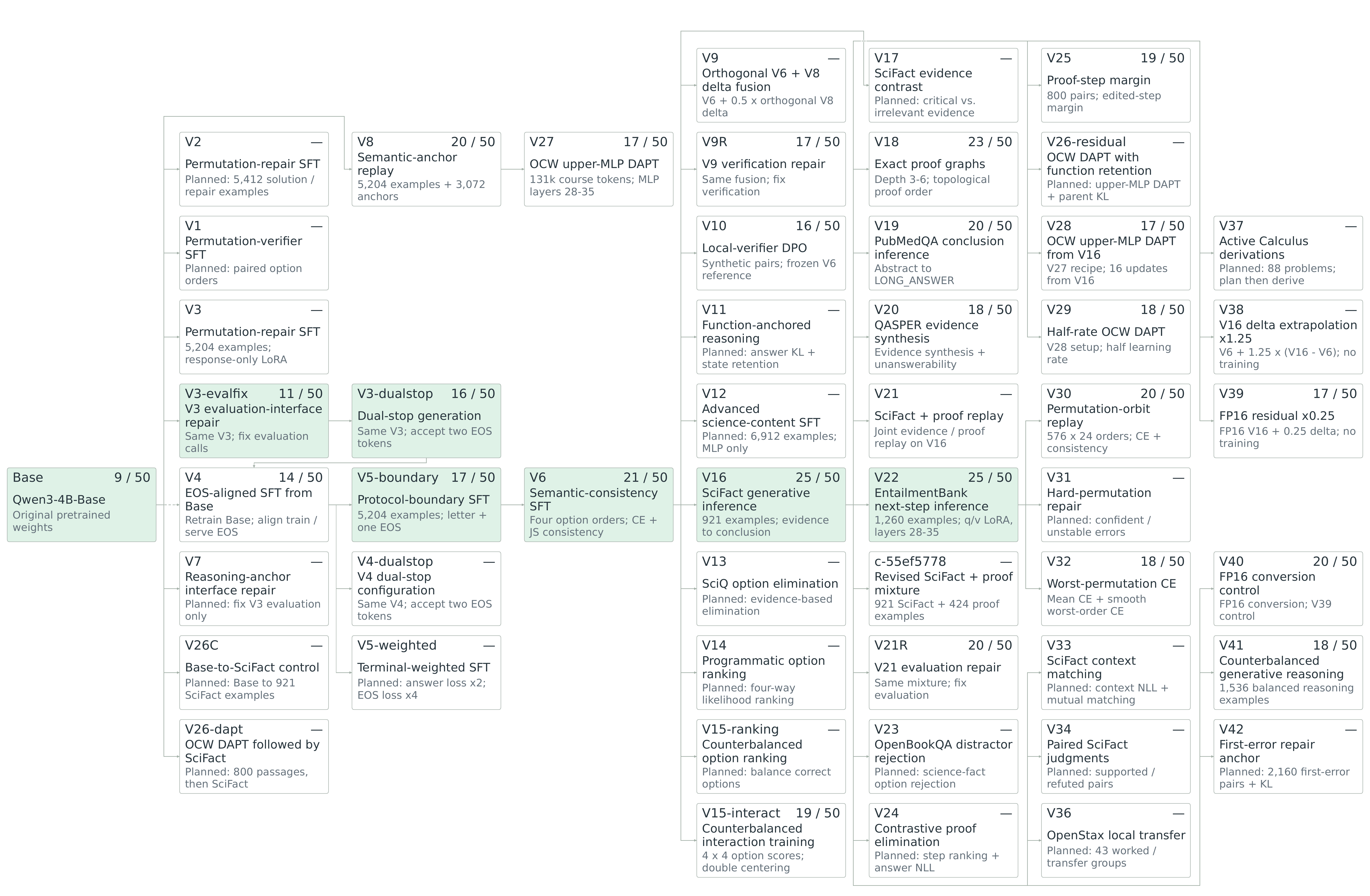}
\caption{\textbf{Method evolution and algorithmic mechanisms of Copanion in LLM post-training.}
Rectangular nodes show method IDs, core mechanisms, and evaluation scores.
Pale green marks historical bests, and ``---'' indicates no valid result.}
\label{fig:copanion-gpqa-method}
\end{sidewaysfigure}

Figures~\ref{fig:codex-flame-tree} and~\ref{fig:copanion-flame-tree}
show the method evolution trees of Codex and Copanion for recommendation
systems, respectively. Figures~\ref{fig:codex-gpqa-method}
and~\ref{fig:copanion-gpqa-method} present their corresponding method
evolution trees of LLM post-training on GPQA, together with
illustrations of proposed mechanisms.

\end{document}